\documentclass[twoside,11pt]{article}
\usepackage[preprint]{jmlr2e}
\usepackage{amsmath,amsfonts}
\usepackage{algorithmic}
\usepackage{algorithm}
\usepackage{array}
\usepackage[caption=false,font=normalsize,labelfont=sf,textfont=sf]{subfig}
\usepackage{textcomp}
\usepackage{stfloats}
\usepackage{url}
\usepackage{verbatim}
\usepackage{graphicx}
\usepackage{cite}
\usepackage{placeins}
\newcommand{\norm}[1]{\| #1 \|}

\usepackage{lastpage}
\jmlrheading{26}{2026}{1-\pageref{LastPage}}{1/21; Revised 5/22}{9/22}{21-0000}{Lucas Perondi Kist, Rodney Fonseca, Guilherme Ludwig and Aluísio Pinheiro}

\ShortHeadings{Warped Wavelets Kolmogorov-Arnold Networks}{Kist, Fonseca, Ludwig and Pinheiro}
\firstpageno{1}

\begin{document}

\title{Warped Wavelets Kolmogorov-Arnold Networks}

\author{\name Lucas Perondi Kist \email lpkist@ime.unicamp.br \\
       \addr Universidade Estadual de Campinas (UNICAMP) \\
        Campinas 13083, Brazil
       \AND
       \name Rodney Fonseca \email rodneyfonseca@ufba.br \\
       \addr Federal University of Bahia\\
       Salvador 40170, Brazil
       \AND
       \name Guilherme Ludwig \email gvludwig@ime.unicamp.br \\
       \addr Universidade Estadual de Campinas (UNICAMP) \\
        Campinas 13083, Brazil
       \AND
       \name Aluísio Pinheiro \email pinheiro@ime.unicamp.br \\
       \addr Universidade Estadual de Campinas (UNICAMP) \\
        Campinas 13083, Brazil}

\editor{My editor}

\maketitle

\begin{abstract}
 We propose the Warped Wavelets Kolmogorov-Arnold Networks (WWKAN). A Kolmogorov-Arnold Network (KAN) is an interpretable representation of a multivariate continuous function. It is used when the domain is bounded and represents the function as a combination of univariate functions, relying on splines to approximate each univariate function. In order to handle multiscale functions we replace splines by warped wavelets and introduce the warped wavelets KAN (WWKAN). Then, we prove theorems about its nonasymptotic rate of convergence in mean integrated squared error (MISE) under suitable conditions. WWKAN reach minimax rates up to a power of a logarithmic factor. When the errors are subexponential, we obtain a comparable result for the warped wavelet estimator of a function, using a type of thresholding. We present a simulation study comparing WWKAN and KAN approximation errors to the theoretical rates of WWKAN. The proposed network's performance is superior when the error has greater variance or the function is less smooth.
\end{abstract}

\begin{keywords}
   deep learning, feed-forward, neural networks, shrinkage, thresholding
\end{keywords}

\section{Introduction}

Deep Learning is generally done through neural networks, especially  multi-layer perceptrons (MLPs; see \citealp{MLP1,MLP2}). The theoretical guarantee of MLPs is given by Universal Approximation Theorem (UAT). It states that these networks can approximate arbitrarily well any continuous function with compact support. 

Other theorems allow to write a multivariate function $f: \mathbb{R}^p\xrightarrow{} \mathbb{R}$ as a combination of univariate functions $g_j:\mathbb{R}\xrightarrow[]{} \mathbb{R}$, $j\in \mathbb{N}$ (see \citealp{toscano2025kkans}). A famous example is the Kolmogorov-Arnold representation theorem (KART; see \citealp{kart}). Some variations of KART proved in \citet{SPRECHER_lip1,sprecher1996numerical,sprecher1997numerical} allow to choose the functions $g_j$ with different types of regularity.

Based on KART, \citet{kan} introduces a new class of neural networks, named Kolmogorov-Arnold Networks (KAN). They extend KART in a way that a neural network with arbitrary width and depth can be built. KAN approximates each univariate function using B-splines. Their approach was adapted to use also wavelets \citep{wavkan} and radial basis functions \citep{kan_radial}.

Wavelets are well known for their good approximation properties of multiscale univariate functions \citep{morettin2017wavelets}. They were designed for domains with equally spaced data points, which is often not the case. \citet{warped_G} introduces warped wavelets to handle the issue of a non-uniform sampling procedure. They also gave rates of convergence in $L_r$ risk for a large class of functions.

Theoretical research on KAN is mainly related to approximation theory and convergence rate. \citet{wang2025kan_mlp} gives a rate of approximation of KAN for multivariate functions in the Sobolev space depending on its depth by proving a relation between KANs and MLPs. \citet{kratsios2025universal_spl}, \citet{chiu2026universal_rbf} and \citet{gleyzer2025universal_sinusoidal} prove that KANs with B-spline, radial basis function and sinusoidal bases are universal approximators, respectively. 

On the other hand, there are not many papers on the approximation properties of KAN and its variations in the presence of noise. To the best of our knowledge, there are only two works in this area. \citet{liu2025ratekan} bounds the mean integrated squared error (MISE, the expected value of $L_2$ loss) between a function composed by univariate functions in the Sobolev space and its KAN approximation. The result is proven for additive and hybrid architectures with two hidden layers for the i.i.d. case with subgaussian errors. Also, \citet{horowitz2007old_kan} considers a similar model before KAN was introduced with subexponential errors, but they only obtain asymptotic results for a nonadaptive estimator. 

 We propose the warped wavelets KAN (WWKAN), which combines KAN with the well-known approximation properties of warped wavelets, especially for non-smooth and multiscale functions. We provide sufficient conditions for nonasymptotic rates of convergence of WWKAN. A simulation study is presented which illustrates how the rates behave empirically, and compare them with KAN.

The main contributions of this paper are the following:
\begin{enumerate}
    \item we introduce WWKAN, which uses warped wavelets to approximate each univariate function;
    \item we provide nonasymptotic theoretical guarantees of the convergence of WWKAN to the objective function in MISE under i.i.d. sampling with subexponential errors;
    \item we bound a measure of complexity of the WWKAN's function class that may be useful to extending our result to other designs and to other warped bases;
    \item we obtain a sharper inequality relating the least squares estimator under subexponential errors and generalize it to handle model selection.
\end{enumerate}
The rest of this paper is organized as follows. Section \ref{sec:background} discusses function spaces, wavelets, warped wavelets, KAN and subexponential distributions. Section \ref{sec:wwav} introduces WWKAN and provides the theoretical results regarding MISE rates of convergence, among others. The simulation studies are presented in Section \ref{sec:results}, whilst conclusions are given in Section \ref{sec:conclusion}. The proofs are gathered in Appendix \ref{app:theorem}.

\section{Background}
\label{sec:background}
This section is devoted to reviewing wavelet theory and Kolmogorov-Arnold Networks (KAN), then we provide some key concepts to develop our method. We first introduce the function spaces of interest and then explore wavelet properties along with their modification to the irregular design (warped wavelets). We then describe how KAN works and its motivation, and define subexponential distributions.

\subsection{Function Spaces}
Let $\Omega\subseteq\mathbb{R}^p$ and $f:\Omega \to \mathbb{R}$. The $L_r$ norm of $f$, $r\geq 1$, is defined as 
$\norm{f}_r = \left(\int_\Omega |f(x)|^r dx \right)^{1/r}.$ The set of square integrable functions is 
$L_2(\Omega) = \left\{ f:\Omega \to \mathbb{R}: \norm{f}_2 <\infty \right\}.$ 
Also, the Lipschitz space is 
$\text{Lip}(\Omega) = \left\{ f:\Omega \to \mathbb{R} :\exists M\in(0,\infty)\text{ such that } |f(x) - f(y)| \leq M|x - y| \right\}$ 
and $\|f\|_{\text{Lip}} = \inf\{M:|f(x)-f(y)|\leq M|x-y|\}.$ 

For a compact interval $\Omega$, we denote by $\mathcal{C}^k(\Omega), k\geq 0$ the Hölder space of functions, that is, functions with $\lfloor k\rfloor$ continuous derivatives and if $k\notin\mathbb{Z}$ the $\lfloor k\rfloor$-th derivative satisfies $|f^{(\lfloor k\rfloor)}(x) - f^{(\lfloor k\rfloor)}(y)| \leq M|x - y|^{k-\lfloor k\rfloor}$ for some $M\in(0,\infty)$ and all $x,y\in\Omega$. Similarly, the space of continuous functions on $[0,1]^p,$ for an integer $p\geq2$ is $\mathcal{C}^0([0,1]^p)$.

If $f \in L_\zeta(\Omega)$, $1 \leq \zeta \leq \infty$, we define the $q-$th difference operator with step $h$ for $q\in \mathbb{N}$ by
$$\Delta_h^qf(x) = \sum_{k=0}^q (-1)^{q-k} \binom{q}{k} f(x + kh)$$
and the $q-$th modulus of smoothness $\omega_{q,\zeta}(f,u) = \sup_{|h| \leq u} \|\Delta_h^qf\|_{\zeta}$ 
for $x\in\Omega$ such that $x+kh\in\Omega$. Then, for $1\leq t<\infty$, $s>0$ and $q>s$, the Besov space is defined by
$$B_{s,\zeta,t}(\Omega) = \left\{ f : \left( \int_0^\infty \frac{1}{u}\cdot\left( \frac{\omega_{q,\zeta}(f,u)}{u^s} \right)^t \, du \right)^{1/t} < \infty \right\}.$$
For $t=\infty$, we define it by
$$B_{s,\zeta,t}(\Omega) = \left\{ f : \sup_u \left( \frac{\omega_{q,\zeta}(f,u)}{u^s} \right) < \infty \right\}.$$
We omit $(\Omega)$ whenever the domain is clear.

\subsection{Wavelets and Warped Wavelets}
Wavelets are a set of functions that form a basis for the space $L_2(\mathbb{R})$ and are localized well in time and frequency domains \citep{morettin2017wavelets}. That is, the values of the coefficients reflect the behavior of the function in the neighborhood of a frequency and a time. Therefore, wavelets are widely used to represent square integrable functions.

Given a wavelet function $\psi(x)$ with bounded domain, we can obtain its associated scaling function $\phi$. Using them, we get the orthonormal basis $\{\phi_{j_0,k},\psi_{j,k}, j\geq j_0,k\in\mathbb{Z}\}$, with $\psi_{j,k}(x)=2^{j/2}\psi\left(2^jx - k\right)$ and $\phi_{j,k}(x)=2^{j/2}\phi(2^jx-k)$. As introduced by \citet{mallat2002mra}, this generates a Multiresolution Analysis (MRA). This means that a function $f\in L_2(\mathbb{R})$ can be uniquely represented as
\begin{equation}
\label{eq:mra}
    f(x) = \sum_{k\in \mathbb{Z}}c_{j_0,k}\phi_{j_0,k}(x)+\sum_{j\geq j_0}\sum_{k\in \mathbb{Z}}d_{j,k}\psi_{j,k}(x).
\end{equation}

When $f$ is sampled in $n=2^J$ equally spaced points, the discrete wavelet transform (DWT) is 
\begin{equation}
\label{eq:dwt}
    f(x) = \sum_{k=0}^{2^{j_0}-1}c_{j_0,k}\phi_{j_0,k}(x)+\sum_{j= j_0}^J\sum_{k=0}^{2^j-1}d_{j,k}\psi_{j,k}(x).
\end{equation}
In this case, it is possible to use Mallat's pyramidal algorithm \citep{mallat2002mra, pyramidalmallat} to compute the coefficients quickly. 

\citet{daubechies1988orthonormal} introduces the family of Daubechies wavelets, that is indexed by $N$ (DAUB$N$) and is compactly supported. The domain of both scaling ($\phi_N$) and wavelet ($\psi_N$) functions is $[0,2N -1]$. However, they need to be modified to become an orthonormal basis for $L_2[0,1]$. In this paper, we use the construction of \citet[Chap. 4]{cohen1993wavelets_interval} because $\phi_N$ and $\psi_N$ still have bounded domain. The same number of basis of the $L_2(\mathbb{R})$ case is used.

We are interested in a non-homogeneous sampling according to some distribution function $G(x)$. Consider a sample $(X_1,Y_1),(X_2,Y_2),\ldots,(X_n,Y_n),n=2^L,L\in\mathbb{Z}$ of the model
\begin{equation}\label{model}
Y_i = f(X_i)+\epsilon_i.
\end{equation}
Assume that $\epsilon_1,\epsilon_2,\ldots,\epsilon_n$ are i.i.d. $N(0,1)$ and $X_1$ is a random variable with probability density function $g$ with the same bounded domain as $f$. \citet{warped_G} proposes to take $j_0=0$ and $\phi_{0,k}=\psi_{-1,k}$ so we can rewrite \eqref{eq:dwt} as
\begin{equation}\label{eq:wav_I}
    f(x) =\sum_{I\in\{(j,k),j\geq-1,k\in \mathbb{Z}\}}d_I\psi_I(G(x)).
\end{equation}
However, the new family $\{\psi_{j,k}(G), j\geq-1, k \in \mathbb{Z}\}$ is not an orthonormal basis.

\citet{warped_G} proves that if $g(x)= G'(x)$ is sufficiently well behaved and the highest level $J$ is such that $2^J \sim (n/\log(n))^{1/2}$, then the estimator
\begin{equation}
    \label{eq:warped}
    \hat{f}(x) =\sum_{j=-1}^J\sum_{k=0}^{2^j-1}\hat{d}_{j,k}I(|\hat{d}_{j,k}|\geq \kappa\lambda_n)\psi_{j,k}(\hat{G}(x)),
\end{equation}
has a good rate of convergence with $\lambda_n=(n/\log(n))^{-1/2}$. We call $\kappa\lambda_n$ the threshold value. 

\subsection{Approximation Theory and Kolmogorov-Arnold Networks}
\citet{kart} proves the Kolmogorov-Arnold Representation Theorem (KART), that is stated in Theorem \ref{thm:kart}.
\begin{theorem}(KART)\label{thm:kart} Let $p\geq 2$ be an integer and $f\in \mathcal{C}^0([0,1]^p)$. Then $f$ can be written as a finite composition of univariate continuous functions:
$$f(x_1,x_2,\ldots, x_p) = \sum_{q=1}^{2p + 1}f_q\left( \sum_{i=1}^p f_{q,i}(x_i)\right),$$
where $f_{q,i}:[0,1]\xrightarrow[]{} \mathbb{R}$ and $f_{q}:\mathbb{R}\xrightarrow[]{} \mathbb{R}$.
\end{theorem}

KART uses two sums to represent $f$. Based on this, \citet{kan} generalizes the representation to $L$ sums with $W_l$ terms (width) in the $(l+1)$-th sum (layer), $l=0,\ldots,L-1$. KAN, proposed in that paper, consists of a network with $L+1$ layers, the first with width equal to the dimension of the input of the function and the last with width equal to one. We now describe their proposal in detail for the case $f:[0,1]^p\to \mathbb{R}$ for the sake of simplicity.

Let $\pmb{x} = (x_1,x_2,\ldots,x_p)$ and define $f(\pmb{x})\equiv KAN(\pmb{x})$ by
$$f(\pmb{x}) = \sum_{i_{L-1}=1}^{W_{L-1}}f_{L-1,1,i_{L-1}}\bigg(
\sum_{i_{L-2}=1}^{W_{L-2}}  \ldots 
\bigg(\sum_{i_2=1}^{W_2} f_{2,i_3,i_2}
\bigg( \sum_{i_1=1}^{W_1} f_{1,i_2,i_1}\bigg(
 \sum_{i_0=1}^{W_0}f_{0,i_1,i_0}(x_{i_0}) \bigg)\bigg)\bigg) \ldots \bigg).$$
$f_{l,q,i}$ refers to the activation function that connects the $i$-th neuron from the layer $l$ to the $q$-th neuron in the layer $l+1$.

\citet{kan} suggests to write
$$f_{l,q,i}(x)=w_{b, l,q,i}r(x)+w_{s,l,q,i}spline_{l,q,i}(x),$$
set $r(x)=x/(1+e^{-x})$ and parameterize $spline_{l,q,i}(x)$ as a linear combination of B-splines:
$$spline_{l,q,i}(x)=\sum_k c_{k,l,q,i}B_k(x).$$
The weights $c_{k,l,q,i}$, $w_{b,l,q,i}$ and $w_{s,l,q,i}$ are trainable and the spline grids are updated during the training stage, while the number of grids is a tuning parameter. The term $r(x)$ is used only for computational stability and to capture a global trend of the function.

The fitted function is
\begin{align}
\label{eq:kan_fitted}
\hat{f}(\pmb{x}) =& \sum_{i_{L-1}=1}^{W_{L-1}}\hat{f}_{L-1,1,i_{L-1}}\bigg(
\sum_{i_{L-2}=1}^{W_{L-2}}  \ldots 
\bigg(\sum_{i_2=1}^{W_2} \hat{f}_{2,i_3,i_2}
\bigg(\sum_{i_1=1}^{W_1} \hat{f}_{1,i_2,i_1}\bigg(
 \sum_{i_0=1}^{W_0}\hat{f}_{0,i_1,i_0}(x_{i_0}) \bigg)\bigg)\bigg) \ldots \bigg),
\end{align}
with
$$\hat{f}_{l,q,i}(x)=\hat{w}_{b, l,q,i}r(x)+\hat{w}_{s,l,q,i}\widehat{spline}_{l,q,i}(x)$$
and 
$$\widehat{spline}_{l,q,i}(x)=\sum_k \hat{c}_{k,l,q,i}B_k(x).$$
The optimization procedure is done through Adam algorithm \citep{adam} using the quadratic loss function.

\subsection{Subexponential Distributions}
A random variable $X$ has a subexponential distribution if there is a constant $\sigma>0$ such that $$P(|X|\geq t)\leq 2e^{-t/\sigma}$$ for all $t\geq 0$. The name of this class comes from the fact that the upper bound is the tail of an exponential random variable.

In addition, for all $r\geq 1$, this implies that $\mathbb{E}|X|^r\leq2r\sigma^r\Gamma(r).$
In particular, if $r\in \mathbb{N}$, then $\mathbb{E}|X|^r\leq 2\sigma^rr!,$ which is used later. Some examples of subexponential distributions are gamma, normal, subgaussian, Poisson and bounded random variables. For further details, see \citet{Vershynin_2026_hdp}.

\section{Warped Wavelets KAN (WWKAN)}
\label{sec:wwav}

WWKAN is the first proposal to employ wavelets in the KAN's training stage which explicitly addresses the issues due to non-equally sampling design. For this, we warp the wavelet basis \citep{warped_G}. Under the warped wavelet basis, we are able to establish technically sound theoretical results.

We now introduce WWKAN and describe its algorithm. We then provide the theoretical guarantees of its performance and some corollaries. As before, we only consider the case of $f:[0,1]^p\to\mathbb{R}$, but the extension to the case $f:[0,1]^p\to\mathbb{R}^d$ is straightforward.

\subsection{Definition of WWKAN}
Wavelets can approximate well univariate functions sampled in an equally spaced design. However, in a KAN-like representation, equally spaced sampled values for every function $f_{l,q,i}$ is a very strong requirement. Therefore, our proposal is to employ warped wavelets to approximate each univariate function. Since every function is unknown, we also have to estimate the corresponding empirical cumulative distribution function (ECDF) of the argument of $f_{l,q,i}$, denoted by $\hat{G}_{l,q,i}$.

Wavelet decompositions are typically performed through the Mallat's pyramidal algorithm. Nevertheless, it is unfeasible in this case because it requires both the observed values of $f_{l,q,i}(x)$ and the ordination of the sampled values $x_{1,l,q,i}, x_{2,l,q,i}, \ldots, x_{n,l,q,i}$. Since we do not have both in any layer, an iterative method is required to apply warped wavelets to KAN. Therefore, we also need to evaluate the basis in all points of interest.

Warped wavelets KAN (WWKAN), follows most of KAN's methodology, but now we write
$$f_{l,q,i}(x)=w_{b,l,q,i}r(x)+w_{w,l,q,i}wavelet_{l,q,i}(x), \quad r(x)=\frac{x}{1+e^{-x}}.$$
We parameterize $wavelet_{l,q,i}(x)$ using DAUB$N$ wavelets in a generalized form of \eqref{eq:warped}:
\begin{align}
\label{eq:wav}
    wavelet_{l,q,i}(x)=&\sum_{k=0}^{2^{j_0}-1}c_{k,l,q,i}\phi_{j_0,k}(\hat{G}_{l,q,i}(x)) +\sum_{j=j_0}^{J_0}\sum_{k=0}^{2^j-1}d_{j,k,l,q,i}\psi_{j,k}(\hat{G}_{l,q,i}(x)),
\end{align} 
and \eqref{eq:wav} is called the warped discrete wavelet transform (WDWT) of $f_{l,q,i}$ if we have $n=2^{J}$ sample points, with $J=J_0$.

The coefficients $d_{j,k,l,q,i}$, $c_{j_0,k,l,q,i}$, $w_{b,l,q,i}$ and $w_{w,l,q,i}$ and the functions $\hat{G}_{l,q,i}$ are trainable. The fitted function $\hat{f}(\pmb{x})$ is given by 

\begin{align}
\label{eq:wwavkan_fitted}
\hat{f}(\pmb{x}) = \sum_{i_{L-1}=1}^{W_{L-1}}\hat{f}_{L-1,1,i_{L-1}}\bigg(
\sum_{i_{L-2}=1}^{W_{L-2}}  \ldots 
\bigg(\sum_{i_2=1}^{W_2} \hat{f}_{2,i_3,i_2}
\bigg(\sum_{i_1=1}^{W_1} \hat{f}_{1,i_2,i_1}\bigg(
 \sum_{i_0=1}^{W_0}\hat{f}_{0,i_1,i_0}(x_{i_0}) \bigg)\bigg)\bigg) \ldots \bigg),
 \end{align}
 where
\begin{align}\label{f_wwavkan_fitted}
\hat{f}_{l,q,i}(x)=\hat{w}_{b,l,q,i}r(x)+\hat{w}_{w,l,q,i}\widehat{wavelet}_{l,q,i}(x),
\end{align}
and
\begin{align}\label{eq:wav_fitted}
\widehat{wavelet}_{l,q,i}(x)=\sum_{k=0}^{2^{j_0}-1}\hat{c}_{k,l,q,i}\phi_{j_0,k}(\hat{G}_{l,q,i}(x)) +\sum_{j=j_0}^{J_0}\sum_{k=0}^{2^j-1}\hat{d}_{j,k,l,q,i}\psi_{j,k}(\hat{G}_{l,q,i}(x)).
\end{align}
For the sake of ease of notation, we denote $\hat{a}_{l,q,i}$ the transformation that becomes the input of $\hat{f}_{l,q,i}$ and $a_{l,q,i}$ the correspondent for $f_{l,q,i}$. That is,
$$\hat{a}_{l,q,i}(\pmb{x}_k)=\sum_{i_{l-1}=1}^{W_{l-1}}\hat{f}_{l-1,1,i_{l-1}}\bigg(
\sum_{i_{l-2}=1}^{W_{l-2}}  \ldots 
\bigg(\sum_{i_2=1}^{W_2} \hat{f}_{2,i_3,i_2}
\bigg(\sum_{i_1=1}^{W_1} \hat{f}_{1,i_2,i_1}\bigg(
 \sum_{i_0=1}^{W_0}\hat{f}_{0,i_1,i_0}(x_{i_0}) \bigg)\bigg)\bigg) \ldots \bigg).$$

WWKAN's procedure is presented in Algorithm \ref{alg:wwavkan}. Given the shape of the network, it is initialized by randomly setting the coefficients in \eqref{eq:wav_fitted}. In each step, the ECDFs are updated, then the fitted values $\hat{y}_i=\hat{f}(\pmb{x}_i),i=1,2,\ldots,n$, are calculated using \eqref{eq:wwavkan_fitted} and the current coefficient values. To do this, we need to numerically evaluate the \citet{cohen1993wavelets_interval} bases at the points $i/n$. After this, the loss function between the fitted and observed values is calculated and used to update the coefficients. We used Adam optimizer, a stochastic gradient descent method, to calculate the optimization direction at each step. Finally, the detail coefficients are thresholded using the desired method and scheme.

\begin{algorithm}[ht]
\caption{WWKAN}
\begin{algorithmic}
\STATE 
\STATE {\textbf{Input:} Shape of the network $[W_0,W_1,\ldots, W_{L-1}]$; wavelet orthogonal basis $\{\phi,\psi\}$, coarser scale $j_0$ and finer scale $J_0$; optimization parameters (optimizer, steps) and threshold parameters (method, scheme)
; train sample $\{(\pmb{x}_1, y_1), (\pmb{x}_2, y_2),\ldots, (\pmb{x}_n, y_n)\}$}\\
\vspace{0.2cm}
\STATE{\textsc{INITIALIZATION:}}
\STATE Initialize the network with shape $[W_0,W_1,\ldots, W_{L-1}]$, with the coefficients $\hat{w}_{b,l,q,i}$, $\hat{w}_{w,l,q,i}$, $\hat{c}_{k,l,q,i}$ and  $\hat{d}_{j,k,l,q,i}$ being randomly assigned;
\vspace{0.2cm}
\STATE{\textsc{TRAIN:}}
\FOR{$s=1,2,\ldots,\text{steps}$}
\STATE{ Update the ECDFs $\hat{G}_{l,q,i}(x) = n^{-1}\sum_{k=1}^nI(\hat{a}_{l,q,i}(\pmb{x}_k)\leq x)$;}
\STATE{Compute $\hat{y}_k=\hat{f}(\pmb{x}_k),k=1,2,\ldots,n$, using \eqref{eq:wwavkan_fitted}}
\STATE{Calculate the loss $\sum_{k=1}^n(y_k-\hat{y}_k)^2$}
\STATE{Update the coefficients $\hat{w}_{b,l,q,i}$, $\hat{w}_{w,l,q,i}$, $\hat{c}_{k,l,q,i}$ and $\hat{d}_{j,k,l,q,i}$ according to the optimizer}
\ENDFOR
\STATE{Estimate the threshold value $\kappa\lambda_n$ using the threshold method}
\STATE{Apply the threshold scheme with $\kappa\lambda_n$ and update $\hat{d}_{j,k,l,q,i}$}
\end{algorithmic}
\label{alg:wwavkan}
\end{algorithm}

We now study the theoretical properties of the WWKAN method. Similarly to \citet{warped_G}, we consider a related estimator for the theoretical results. Assume we have a random sample $(\pmb{X}_1,Y_1), (\pmb{X}_2,Y_2),\ldots,(\pmb{X}_{2n},Y_{2n})$.
We randomly split the sample in $(\pmb{X},\pmb{Z}),$ $\pmb{X}=(\pmb{X}_1, \ldots, \pmb{X}_{n})$ and $\pmb{Z}=(\pmb{Z}_1, \ldots, \pmb{Z}_{n})$, with $\pmb{Z}$ being used to estimate the ECDFs and $\pmb{X}$ to optimize the coefficients. We also drop the $r(x)$ term of each univariate function as it only serves for computational stability and consider only the warped wavelets' approximation properties. Consider the following classes of functions with $J\in \mathbb{N}$ and $2^J\leq n$:
\begin{align}\label{eq:ww_space}
    &\mathcal{H}_{J}(C) =\left\{h: h(x) =\sum_{k=0}^{2^{j_0}-1}c_{j_0,k}\phi_{j_0,k}(x) +\sum_{j=j_0}^{J}\sum_{k=0}^{2^j-1}d_{j,k}\psi_{j,k}(x), \quad|d_{j,k}|,|c_{j,k}|\leq C2^{-j} \right\}\\\label{eq:ecdf_space}
    &\mathcal{G}_n(\pmb{Z}) = \left\{g :g(x) =\frac{1}{n}\sum_{k=1}^{n} I(a(\pmb{Z}_k)\leq x) \right\}\\
    &\mathcal{J}_{n,J}(C,\pmb{Z}) = \bigg\{h\circ g: h\in \mathcal{H}_{J}(C), g\in \mathcal{G}_n(\pmb{Z})\bigg\}.
\end{align}
Notice that $\mathcal{G}_n(\pmb{Z})$ warps the input and $\mathcal{H}_J(C)$ evaluates the input in the wavelet basis and both are deterministic given $\pmb{Z}$. Also, if $h\in\mathcal{H}_{J}(C)$, then $h$ is bounded by a constant independent of $J$ (this fact is an assumption of auxiliary results). For a fixed $\pmb{W}=(W_0,W_1,\ldots, W_{L-1}),W_l\in \mathbb{N}, W_0=p$ define 
\begin{align}\label{eq:wwavkan_fun_class}
    \mathcal{F}_{n,J}(C, \pmb{Z},\pmb{W})=\Bigg\{&f:[0,1]^p\to \mathbb{R}\bigg|\notag\\
    &f(\pmb{x}) = \sum_{i_{L-1}=1}^{W_{L-1}}f_{L-1,1,i_{L-1}}\bigg(
\sum_{i_{L-2}=1}^{W_{L-2}}  \ldots 
\bigg(
 \sum_{i_0=1}^{W_0}f_{0,i_1,i_0}(x_{i_0})\bigg) \ldots \bigg),\\ &f_{l,q,i}\in \mathcal{J}_{n,J}(C,\pmb{Z}) \Bigg\}\notag.
\end{align}
 Then, the WWKAN estimator is 
 $$\tilde{f}^J(\pmb{X}) = \arg\min_{g\in\mathcal{F}_{n,J}(C,\pmb{Z},\pmb{W})}\sum_{i=1}^n(Y_i-g(\pmb{X}_i))^2.$$

\subsection{Theoretical Guarantees of WWKAN}
\label{sec:thms}
If we set the wavelet coefficient $\hat{w}_{w,l,q,i}=0$ for all $l,q,i$ in \eqref{eq:wav_fitted}, that is, every univariate function as a linear combination of fixed $r(x)$, we obtain a traditional neural network. In this case, all the convergence results for MLPs are valid (see \citealp{suh2025res_mlps} for some results). 

However, we are interested in the approximation properties of warped wavelets to obtain rates of convergence. Therefore, our results are established by setting the coefficient of $r(x)$ equal to zero, $\hat{w}_{b,l,q,i}=0$ for all $l,q,i$ and fixing the shape. That is, unlike what happens to MLPs, whose width or depth has to change, in WWKAN both are kept fixed as the sample size increases. 

We consider the problem of bounding the $L_2$ risk of the WWKAN estimator obtained by minimizing the squared loss. The theoretical results are obtained for the case of i.i.d. $\pmb{X}_i$ independent of the i.i.d. subexponential errors. The results are stated for the case of known and unknown smoothness parameter of the target functions. We now list the assumptions used in the results:
\begin{enumerate}
    \item[(A1)] We have a random sample of the model
$Y_i=f(\pmb{X}_i)+\varepsilon_i, i=1,2,\ldots, n,$
where $\mathbb{E}(\varepsilon_i)=0,$ $\varepsilon_i$ is subexponential with parameter $\sigma$ and is independent of $\pmb{X}_i$, $\pmb{X}_i\in[0,1]^p$, and $\|f\|_\infty\leq B$ with $B\geq 1$. 
\item[(A2)] We also have an auxiliary random sample $\pmb{Z}_1,\pmb{Z}_2,\ldots,\pmb{Z}_n$ independent of $\pmb{X}$;
\item[(A3)] $f$ admits a KAN-like representation
\begin{align*}
    f(\pmb{x}) =& \sum_{i_{L-1}=1}^{W_{L-1}}f_{L-1,1,i_{L-1}}\bigg(
\sum_{i_{L-2}=1}^{W_{L-2}}  \ldots 
\bigg(
 \sum_{i_0=1}^{W_0}f_{0,i_1,i_0}(x_{i_0}) \bigg) \ldots \bigg),
\end{align*}
where $W_0=p$, each $f_{l,q,i}\in B_{s_{l,q,i},\zeta_{l,q,i},t_{l,q,i}}$, with $1\leq \zeta_{l,q,i},t_{l,q,i}\leq \infty$, $s_{l,q,i}>1+1/\zeta_{l,q,i}$ for $l\leq L-1$ and all $q,i$, and $W_{max}=\max_lW_l$. Let $s^{(r)}_{l,q,i}= s_{l,q,i}-\max\{1/\zeta_{l,q,i}-1/r,0\}$, $s = \max_{l,q,i}s_{l,q,i}$ and $s^{(r)} = \min_{l,q,i}s^{(r)}_{l,q,i}$. In addition, the argument of $f_{l,q,i}$ has distribution $G_{l,q,i}$ and density $g_{l,q,i}$ such that $G_{l,q,i}\in\mathcal{C}^{k}$ with $k>s$ and $0<m\leq g_{l,q,i}(x)\leq M<\infty$. Also, $\pmb{X}_1$ has joint density $g_{\pmb{X}}$ such that $0<m_{\pmb{X}}\leq g_{\pmb{X}}(x)\leq M_{\pmb{X}}<\infty$;
\item[(A4)] The orthonormal and compactly supported wavelet basis satisfies $\phi\in\mathcal{C}^{k'},k'>s$.
\end{enumerate}

In (A1), we assume that we have a random sample and the errors are subexponential. As we discussed before, \citet{liu2025ratekan} is the only work similar to ours, but they assume subgaussian errors, so our assumption is weaker. It also states that $\pmb{X}_1$ has bounded domain, which is usual to effectively estimate $f$, taken as continuous (so it is also bounded). (A2) is an important assumption to the class of estimators to be fixed, but is not a restricting assumption. Assumption (A3) simply states that there exists a representation to be estimated by our method. As discussed in \citet{kan}, typical functions may have such representation, so this is can be useful in practice. The regularity conditions on $f_{l,q,i}$ and $G_{l,q,i}$ are used to prove that $f_{l,q,i}\circ G^{-1}_{l,q,i}\in B_{s_{l,q,i},\zeta_{l,q,i},t_{l,q,i}}$ and the lower bound on $g_{l,q,i}$ and $g_{\pmb{X}}$ is used to work on usual $L_2$ norm. Although we stated the proofs using (A3), our results still hold under the weaker assumption that $f_{l,q,i}\circ G^{-1}_{l,q,i}\in B_{s_{l,q,i},\zeta_{l,q,i},t_{l,q,i}}$ and $g_{l,q,i}$ is bounded by below. Assumption (A4) is usual in wavelet theory to guarantee that the function can be well approximated by the chosen basis.

\subsubsection{Known smoothness parameter}
When the smoothness parameter is known, we can choose the optimal resolution level $J$ to get the rates. The convergence result is given in Theorem \ref{thm:rate_wwavkan}. This estimator of a multivariate function not only does not suffer from the curse of dimensionality (since the dimension $p$ does not appear in the rate of convergence), but also attains the same rate of convergence of the best linear warped wavelets estimators in the univariate case, that are minimax up to a power of a logarithmic factor when $\zeta\geq 2$.

\begin{theorem} \label{thm:rate_wwavkan}
    Suppose that (A1)-(A4) hold. If $s^{(2)}$ is known, then the WWKAN estimator $\tilde{f}^J$ with $2^J\sim (n/\log(n))^{1/(1+2s^{(2)})}$ satisfies
\begin{equation*}
    \mathbb{E}\|f-\tilde{f}^J\|_2^2\leq C\left(\frac{n}{\log(n)}\right)^{-2s^{(2)}/(1+2s^{(2)})}
\end{equation*}
for some $C>0$ and all $n$ such that $n^2\geq 2^JW_{max}.$
\end{theorem}

The proof of Theorem \ref{thm:rate_wwavkan} is done in two steps: first, we apply an inequality that bounds the MISE of the WWKAN estimator by a term that depends on the complexity of $\mathcal{F}_{n,J}(C,\pmb{Z},\pmb{W})$ and a term that depends on the MISE of the best function in the class. In the remaining of this subsection, we define some quantities and objects, provide the key results and use them to prove Theorem \ref{thm:rate_wwavkan}. The other proofs are in Appendix \ref{app:theorem}.

As defined in \citet{vandergeer2009empirical}, for each $\delta>0$, let $g_1,\ldots, g_n$ be a collection of functions such that for every $g\in \mathcal{G}$ there exists a $1\leq j\leq n$ that satisfies $\|g-g_j\|_r\leq \delta$. The smallest value of $n$ for which it holds is the covering number of $\mathcal{G}$, denoted by $N(\delta, \|.\|_r, \mathcal{G})$. \citet{anthony2009livro_nnlearning} defines a related quantity. Given a sequence $x=(x_1,\ldots,x_k)\in \mathcal{X}^k$, let
$\mathcal{G}_{|x}=\{(g(x_1), \ldots,g(x_k)):g\in\mathcal{G}\},$
so that the uniform covering number is 
$N_k(\delta,\mathcal{G})=\sup_{x\in\mathcal{X}^k}N(\delta,\|.\|_\infty,\mathcal{G}_{|x}).$

We now state the inequality that is used as the first step in the proof. It is stated for the case of is subexponential response so that this is where this assumption appears. It is sharper than Equation A.6 of the supplementary material of \citet{jiao2023erm_inequality} by a $\log(n)^4$ factor in the complexity of the class but we pay the price of adding a $n^{-1}$ factor. This does not worsen the bound unless the complexity shrinks with $n$, which is very unusual. We do not explicitly prove Proposition \ref{prop:ineq_adap_conhecido}, but a more general version of it (Proposition \ref{prop:ineq_adap}) is proved in Appendix \ref{app:theorem} and after it we discuss how to adapt the argument to prove Proposition \ref{prop:ineq_adap_conhecido}.

\begin{proposition}\label{prop:ineq_adap_conhecido}
Suppose that (A1) holds, that $\|h\|_\infty \leq B$ for all $h\in \mathcal{F}_{j}$ with $B\geq 1$ and $j$ known and that $\pmb{X}$ has joint density $g_{\pmb{X}}$ such that $0<m_{\pmb{X}}\leq g_{\pmb{X}}(x)\leq M_{\pmb{X}}<\infty$, and let $C_1'=128\sigma^2+(4B+2)\sigma$, $C_2'=4140B^4$ and $C_3'=6C_1'+9C_2'+21\sigma+129B$. Then $\tilde{f}^j$, the least squares estimator of $f$ in the class $\mathcal{F}_j$ satisfies
\begin{equation}\label{eq:prop3}
    \mathbb{E}\|f-\tilde{f}^j\|_2^2\leq 2 \frac{M_{\pmb{X}}}{m_{\pmb{X}}} \inf_{h\in \mathcal{F}_j}\mathbb{E}\|f-h\|_2^2+\frac{(2C_1'+C_2')}{m_{\pmb{X}}}\frac{\log(N_{n}(\frac{1}{n},\mathcal{F}_j))}{n}+\frac{C_3'}{m_{\pmb{X}}n}.
\end{equation}
\end{proposition}

We shall apply Proposition \ref{prop:ineq_adap_conhecido} to the WWKAN class of estimators $\mathcal{F}_{n,J}(C,\pmb{Z},\pmb{W})$. Therefore, we need to bound both the complexity and the infimum of the MISE in the class. The first one is given in Proposition \ref{prop:bound_complexity}.

\begin{proposition}\label{prop:bound_complexity} Suppose that (A1)-(A3) hold, fix $\pmb{W}$ and let $W_{max}=\max_{l}W_l, K_l=2n$ for $l\leq L-2$ and $K_{L-1}=n$. If $n^2\geq dW_{max}$, then for all $\pmb{Z}$ and $\delta>0$,
\begin{align*}
    \log(N_n(\delta,\mathcal{F}_{n,J}(C, \pmb{Z}, \pmb{W}))\leq& d \sum_{l=0}^{L-2}W_lW_{l+1}\log\left(\frac{2en^2}{d}\right)+dW_{L-1}\log\left(\left\lceil\frac{CdW_{L-1}B}{\delta}\right\rceil\right).
\end{align*}
\end{proposition}

Taking $\delta = 1/n$ and $1\leq d\leq n$ that may depend on $n$ (in particular, we use $d=2^j$), we have that 
\begin{align}
    \log(N_{n}(1/n,\mathcal{F}_{n,J}(C, \pmb{Z}, \pmb{W}))&\leq d\log\left(\frac{2en^2}{d}\right) \sum_{l=0}^{L-2}W_lW_{l+1}+dW_{L-1}\log\left(\left\lceil 2CndW_{L-1}B\right\rceil\right)\notag\\
    &\leq C_2d\log(n)\label{eq:bound_complex}
\end{align}
for some constant $C_2$ that does not depend on $n$.

To bound the second term, we shall consider an oracle estimator. Let $f:[0,1]\to \mathbb{R}, f\in B_{s,\zeta,t},$ with $1\leq\zeta,t\leq \infty$ and $s> 1+1/\zeta$ and $X_1,\ldots, X_n$ an i.i.d. sample with distribution function $G$ and density $g$ on $[0,1]$ bounded above and below. Denote the warped wavelet expansion of $f$ by $f(x)=\sum_{j=-1}^\infty\sum_k\beta_{j,k}\psi_{j,k}(G(x))$, the ECDF estimator of $G$ by $\hat{G}_n$ and let $\hat{f}^J(x) =\sum_{j=-1}^J\sum_k\beta_{j,k}\psi_{j,k}(\hat{G}_n(x)).$ Then the oracle estimator $\hat{f}^J$ is obtained by replacing $f_{l,q,i}$ by $\hat{f}_{l,q,i}^J$ and its rate of convergence is given in Proposition \ref{prop:rate_wwavkan_deep_hat}.

\begin{proposition}    \label{prop:rate_wwavkan_deep_hat}
Suppose that (A3) and (A4) hold, and that we have a random sample $\pmb{X}_1,\pmb{X}_2,\ldots, \pmb{X}_n$, where $\pmb{X}_1\in[0,1]^p$. Then, the oracle estimator $\hat{f}^J$ satisfies
\begin{equation}\label{eq:prop5}
    \mathbb{E}\norm{f - \hat{f}^J}_r^r  \leq C\left(2^{-Jrs^{(r)}}+n^{-r/2}\right)
\end{equation}
for some $C>0.$
\end{proposition} 

Substituting the bounds from \eqref{eq:bound_complex} and \eqref{eq:prop5} with $r=2$ in \eqref{eq:prop3}, we obtain that for each $j$ fixed 
\begin{align*}
    \mathbb{E}\|f-\tilde{f}^j\|_2^2&\leq 2\frac{M_{\pmb{X}}}{m_{\pmb{X}}}C\left(2^{-2js^{(2)}}+n^{-1}\right)+\frac{(2C_1'+C_2')}{m_{\pmb{X}}}\frac{C_22^j\log(n)}{n}+\frac{C_3'}{m_{\pmb{X}}n}\\
    &\leq C_4\left(2^{-2js^{(2)}}+\frac{2^j\log(n)}{n}+n^{-1}\right),
\end{align*}
and equaling the rates depending on $j$ yields $2^j\sim [n/\log(n)]^{1/(1+2s^{(2)})}$ and the optimum rate $$\mathbb{E}\|f-\tilde{f}\|_2^2\leq C_4\left(\frac{n}{\log(n)}\right)^{-2s^{(2)}/(1+2s^{(2)})}+C_4n^{-1}\leq C_5\left(\frac{n}{\log(n)}\right)^{-2s^{(2)}/(1+2s^{(2)})}.$$  

\subsubsection{Unknown Smoothness}
In practical cases, the smoothness parameter is unknown. In this case, we need a fully adaptive estimation procedure. Let $\mathcal{F}_j=\mathcal{F}_{n,j}(C,\pmb{Z},\pmb{W})$, $J=\lfloor\log_2(n)\rfloor$ and define
$$(\tilde{J},\tilde{f}^{\tilde{J}})=\arg\min_{0\leq j \leq J,h\in \mathcal{F}_j}\left\{\frac{1}{n}\sum_{i=1}^n(Y_i-h(\pmb{X}_i))^2+\lambda \frac{\log(n)}{n}2^j\right\},$$
where $\lambda$ is large enough. The fully adaptive WWKAN estimator is $\tilde{f}^{\tilde{J}}$ and its convergence result is given in Theorem \ref{thm:rate_wwavkan_adap}. Similarly to the known smoothness estimator, this estimator of a multivariate function also does not suffer from the curse of dimensionality and attains the same rate of convergence of the best linear warped wavelets estimators in the univariate case, that are minimax up to a power of a logarithmic factor when $\zeta\geq 2$.

\begin{theorem} \label{thm:rate_wwavkan_adap}
Suppose that (A1)-(A4) hold and $s^{(2)}$ is unknown. Then, $\tilde{f}^{\tilde{J}}$ satisfies
\begin{equation*}
    \mathbb{E}\|f-\tilde{f}^{\tilde{J}}\|_2^2\leq C \left(\frac{n}{\log(n)}\right)^{-2s^{(2)}/(1+2s^{(2)})}
\end{equation*}
for some $C>0$ and all $n$ such that $n\geq W_{max}$.
\end{theorem}

The proof of Theorem \ref{thm:rate_wwavkan_adap} is similar to the proof of Theorem \ref{thm:rate_wwavkan}, so it deferred to Appendix \ref{app:theorem}.

\subsubsection{Some corollaries}
We developed the theoretical results for WWKAN, so that they hold for multivariate functions. However, similar arguments lead to a theoretical result on the rate of convergence of warped wavelets. There are some results on the rate of convergence of the warped wavelet estimator in the case of errors with weaker tails (see \citealp{Chagny_2013}), but we state Corollary \ref{cor:rate_warped_wavelets} for the sake of completeness. It states that the warped wavelets estimator with threshold in the levels attains the same rate of convergence of the best linear warped wavelets estimators in the univariate case with subgaussian errors. The idea of the proof is given in Appendix \ref{app:theorem}.

\begin{corollary}\label{cor:rate_warped_wavelets}
    Suppose that (A1),(A2) and (A4) hold with $p=1$ and that $f\in B_{s,\zeta,t}$, with $1\leq \zeta,t\leq \infty$ and $s>1+1/\zeta$ and let $s^{(r)}= s-\max\{1/\zeta-1/r,0\}$. Denote the distribution of ${X}_1$ by $G_{{X}}$ and its density by $g_{{X}}$, and assume that $G_{X}\in\mathcal{C}^{k},k>s$ and $0<m\leq g_{X}(x)\leq M<\infty$. Denote $\hat{f}^j$ the warped wavelet estimator of $f$ truncated at the level $j$ and let 
    $$\hat{J}=\arg\min_{0\leq j \leq J}\left\{\frac{1}{n}\sum_{i=1}^n(Y_i-\hat{f}^j({X}_i))^2+\lambda \frac{\log(n)}{n}2^j\right\}.$$
         If $\lambda$ is large enough, then
\begin{equation*}
    \mathbb{E}\|f-\hat{f}^{\hat{J}}\|_2^2\leq C\left(\frac{n}{\log(n)}\right)^{-2s^{(2)}/(1+2s^{(2)})}
\end{equation*}
for some $C>0$ and all $n\geq 1$.
\end{corollary}

In addition, Corollary \ref{cor:minimax} states that our result is minimax except for a power of $\log(n)$ factor in the class of functions that satisfies the assumptions of Theorem \ref{thm:rate_wwavkan_adap} if $\zeta\geq 2$. 

\begin{corollary}\label{cor:minimax}
Suppose that (A1)-(A4) hold, denote the class of functions that satisfy the (A3) by $\mathcal{F}$ and let $\mathcal{F}_n$ be the class of estimators that satisfy (A3). Then, there is $C>0$ such that
\begin{equation*}
    Cn^{-2s/(1+2s)} \leq \inf_{\hat{f}_n\in\mathcal{F}_n}\sup_{f\in\mathcal{F}}\mathbb{E}\|f-\hat{f}_n\|_2^2.
\end{equation*}
\end{corollary}
\begin{proof}
As \citet{horowitz2007old_kan} argues, if $\varepsilon_i\sim N(0,1)$ and all the univariate functions but one were known, then the result would be optimal. In our setting, \citet[Thm. 1]{donoho1998minimax} specifies that the optimal rate is such that $\inf_{\hat{f}_n}\mathbb{E}\|f-\hat{f}_n\|_2^2\geq Cn^{-2s/(1+2s)}$.
\end{proof}

We also obtain a result in the direction of interpretability of the fitted functions. Corollary \ref{cor:interpret} states that if the univariate functions are identifiable, then the fitted functions approximate them. That is, each univariate function is well approximated by the respective univariate function of WWKAN. The proof follows from similar arguments of the proof of Theorem \ref{thm:rate_wwavkan_adap} (see Appendix \ref{app:theorem}), so we do not prove it here.
\begin{corollary}\label{cor:interpret}
Suppose that (A1)-(A4) hold. If the conditions in \citet[Thm. 4.2]{horowitz2007old_kan} and the conjectures hereafter hold, then the WWKAN estimator satisfies
$$\mathbb{E}\|f_{l,q,i}-\tilde{f}_{l,q,i}^{\tilde{J}}\|_2^2\leq C \left(\frac{n}{\log(n)}\right)^{-2s^{(2)}/(1+2s^{(2)})}$$
for some $C>0$ for all $l,q,i$. 
\end{corollary}
\section{Experiments}
\label{sec:results}
In this section, we detail the simulation performed to evaluate WWKAN's. KAN was also considered, and we tested two architectures: the correct one and one that is arbitrarily good if the function is continuous by Theorem \ref{thm:kart}: $[p,2p+1,1]$. We then compare the empirical rates of decaying of the squared loss between the estimator and 10,000 uniformly drawn points. We consider the estimator described in Algorithm \ref{alg:wwavkan} with hard thresholding. The implementation of WWKAN and the codes required to reproduce the simulations of this section are available at \url{https://github.com/lpkist/WWKAN/}.

\subsection{Experiment Design and Data}
We performed a simulation study with three multivariate functions defined on $[-1,1]^p$ with different regularities. The functions are 
\begin{enumerate}
    \item $f_1(x,y)=\exp(\sin(\pi x)+y^2)$;
    \item $f_2(x,y)=g(\sin(10\pi x)+e^{y/2}\sin(5\pi y)), \quad g(a) = \begin{cases}
        a^2,\quad& a<1\\
        2\ln(a)+1,&1\leq a.
    \end{cases}$;
    \item $f_3(x,y)=\sin\left(\frac{1}{|x+y|}\right)$.
\end{enumerate}
The first was proposed in \citet[Sec. 3.1]{kan} and it is composed of functions in $\mathcal{C}^\infty$ that can be well approximated by a cubic polynomial, so KAN is expected to outperform the others and the rate of convergence of WWKAN depends on the regularity of the basis. The second combines oscillating functions with a function that only has one continuous derivative, but a bounded second derivative a.e., so that it is in $B_{2,\infty,\infty}$. The third is a limit case, where the target function is $\mathcal{C}^{1/2}$, corresponding to the space $B_{1/2,\infty,\infty}$.

We considered $n\in\{50, 100, 200, 500, 1000\}$ i.i.d. samples of six settings. In settings 1-3, $\pmb{X}$ has uniform distribution on $[-1,1]^p$; in settings 4-6, $\pmb{X}\sim TN(\pmb{0},I_2,[-1,1]^2)$, a standard multivariate normal truncated on $[-1,1]^2$. The errors in setting $C$ have distribution $N(0,\sigma_c^2)$ with $C\equiv c \pmod{3}$ and $\sigma^2_1<\sigma^2_2<\sigma^2_3$. To reduce the effect of randomness in the estimates and evaluate the variability of the errors across different samples, we did 500 independent replications of each setting.

As discussed before, WWKAN uses $2^J\sim \sqrt{n/\log(n)}$ parameters for each function, while KAN approximates each univariate function using $G$ grid points and a B-spline of degree $k=3$, so there are $G+k$ parameters. Therefore, if $G=2^J$, both models have comparable number of parameters. We compared four estimators: KAN and WWKAN with the true shapes (based on the representation of the true function) and with shape $[2,5,1]$.

We selected the penalization term $\lambda$ (KAN) and learning rate $\gamma$ (KAN and WWKAN) using 10 or 20 independent simulations. We tried $\lambda\in \{10^{-4}, 10^{-3}\}$ and $\gamma \in\{5\cdot 10^{-3}, 10^{-2}, 5\cdot10^{-2}, 10^{-1}\}$ and chose the combination that had the best performance in the validation set overall, but the results were similar in most cases. We then fixed this combination of hyperparameters for the 500 replications of both the configuration and the version with truncated normal covariates.

\subsection{Results of the Simulation Study}
We now present the results of the simulation study. In the plot, we display the quartiles of the natural logarithm of the estimated $L_2$ loss in the test sample. In this way, we can evaluate how stable the methods are and how the loss behaves when $n$ grows. The black line is the upper bound for the loss given in Theorem \ref{thm:rate_wwavkan_adap}, but we shall use it only as a baseline because the constant may be very large. 

\begin{figure}[ht]
\centering
\includegraphics[width=\textwidth]{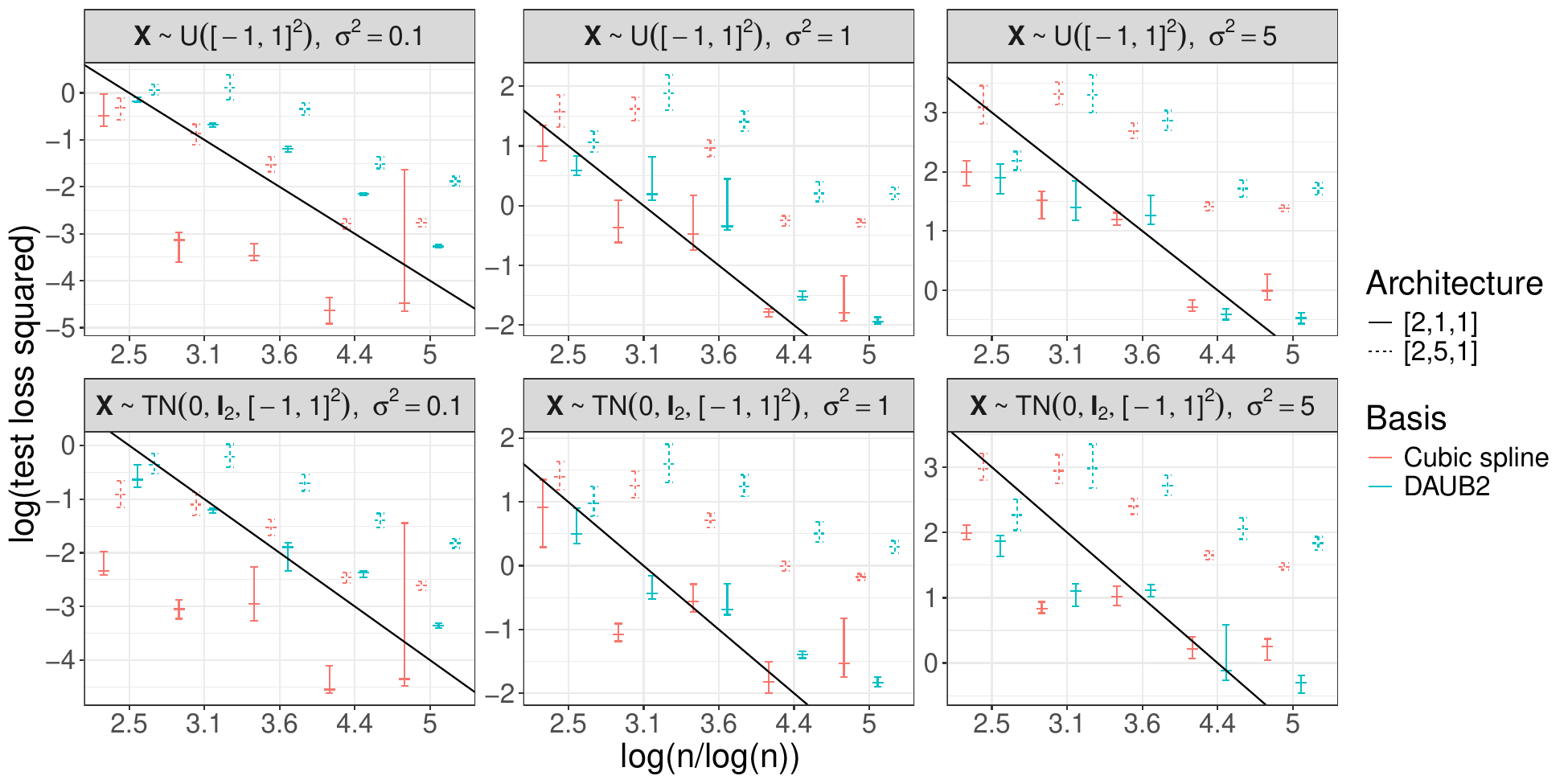}
\caption{Quartiles of the natural logarithm of the estimated $L_2$ loss in the test sample of $f_1$. The architecture [2,1,1] is correctly specified and [2,5,1] is misspecified. The black line is the upper bound from Theorem \ref{thm:rate_wwavkan_adap} and its slope is -1.}
\label{fig:fun1}
\end{figure}

Figure \ref{fig:fun1} presents the quartiles of the $L_2$ loss of $f_1$. As expected, KAN's loss with shape [2,1,1] drops considerably when enough grids are added when $\sigma^2=0.1$, because all the functions are $\mathcal{C}^\infty$. However, as the noise variance increases, the advantage of KAN decreases and WWKAN becomes a little better for the larger sample sizes, especially when $\sigma^2=5.$ In addition, a big variability in the loss is more common in KAN than in WWKAN, suggesting that our proposal is more stable in this case. Also, both approximately follow the upper bound, even under misspecification of the architecture, and in this case KAN is better than WWKAN.

\begin{figure}[htb]
\centering
\includegraphics[width=\textwidth]{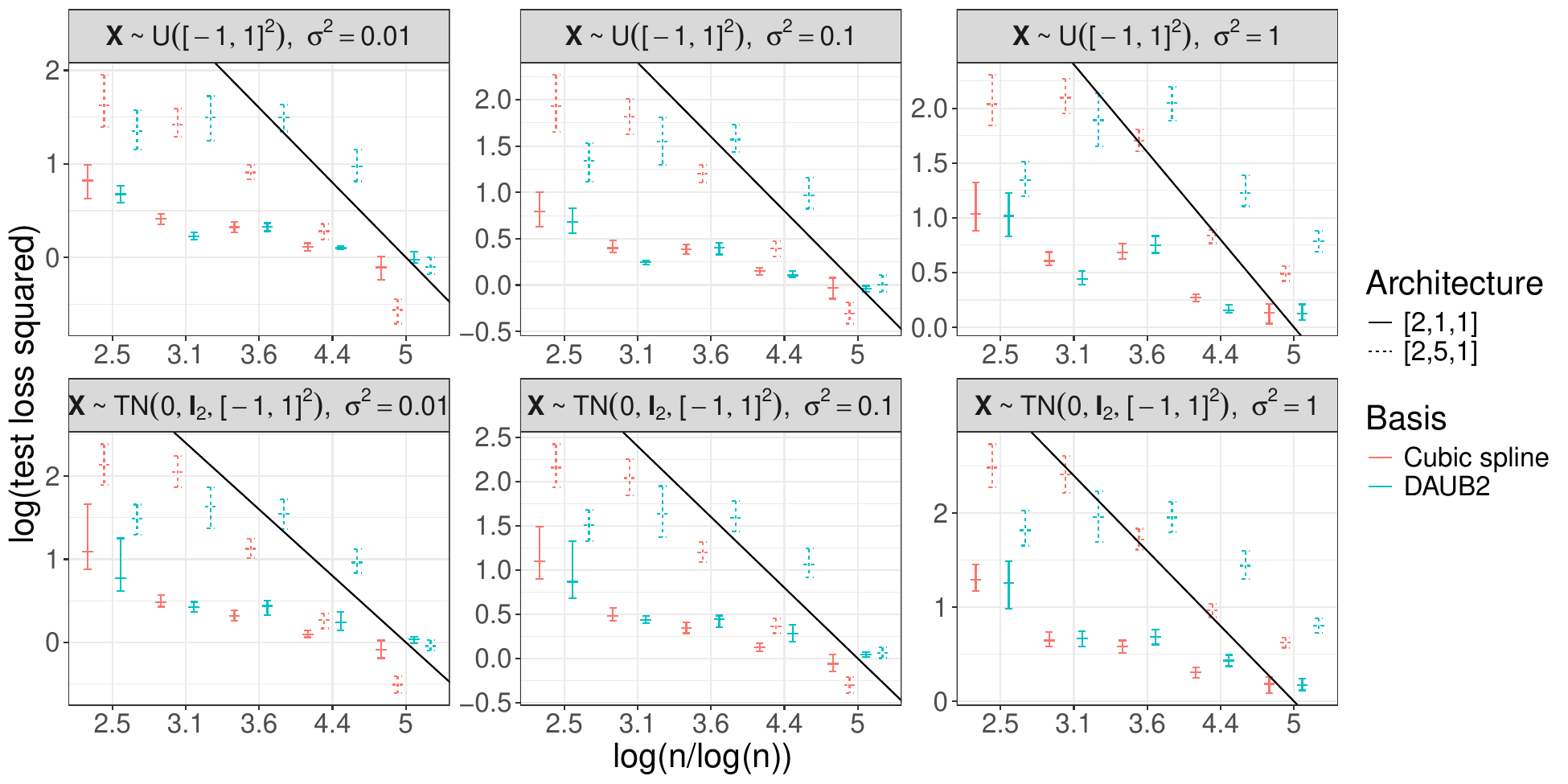}
\caption{Quartiles of the natural logarithm of the estimated $L_2$ loss in the test sample of $f_2$. The architecture [2,1,1] is correctly specified and [2,5,1] is misspecified. The black line is the upper bound from Theorem \ref{thm:rate_wwavkan_adap} and its slope is -0.8.}
\label{fig:fun2}
\end{figure}

The quartiles of the errors of $f_2$ are displayed in Figure \ref{fig:fun2}. In this case, only the misspecified architecture follows the black line for $n\geq 200$, while the loss is decaying in a slower rate in the other cases. Also, for small $n$, WWKAN is marginally better than KAN in both architectures, but our method becomes worse in the [2,5,1] case when $n$ grows. As before, as $\sigma^2$ increases, WWKAN becomes more competitive and even outperforms KAN in some cases.

\begin{figure}[htb]
\centering
\includegraphics[width=\textwidth]{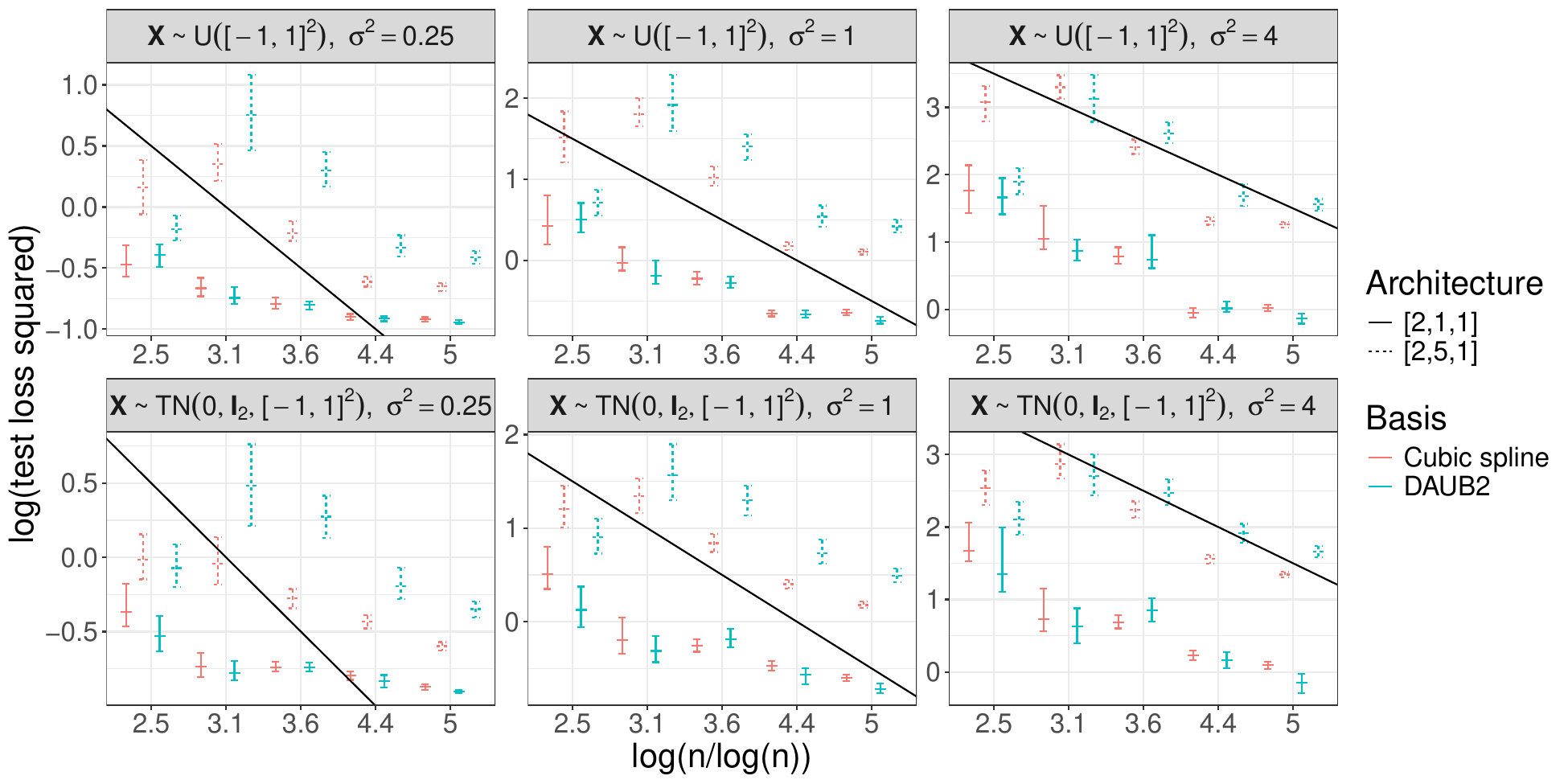}
\caption{Quartiles of the natural logarithm of the estimated $L_2$ loss in the test sample of $f_3$. The architecture [2,1,1] is correctly specified and [2,5,1] is misspecified. The black line is the extension of upper bound from Theorem \ref{thm:rate_wwavkan_adap} and its slope is -0.5, but the $f_3$ does not satisfy the assumptions.}
\label{fig:fun3}
\end{figure}

Figure \ref{fig:fun3} shows the quartiles of the errors of $f_3$. This function does not satisfy the assumptions of Theorem \ref{thm:rate_wwavkan_adap}, but the errors decay in the rate as $n$ and $\sigma^2$ increase. Under misspecification, KAN outperforms WWKAN in most cases, but in the architecture [2,1,1] WWKAN is similar or better than KAN almost always. As before, WWKAN becomes better than KAN as $\sigma^2$ increases.

Overall, Figures \ref{fig:fun1}, \ref{fig:fun2} and \ref{fig:fun3} suggest that for small sample sizes ($n\leq 100$) WWKAN is preferable to KAN if the functions are not very smooth or have multiscale components. The same happens when the true architecture is known and the variance of the error is large or the functions are not smooth. On the other hand, when the functions are well approximated by polynomials and there is low error, KAN outperforms WWKAN if there are enough grid points and the sample size is not big enough to the wavelets capture all the components of the functions. As expected, the theoretical rate seems to be followed for larger and noisier samples since the constant may be large, so it only becomes sharp for a large $n$.
\FloatBarrier
\section{Conclusion}
\label{sec:conclusion}
In this paper we introduce the warped wavelets Kolmorogov-Arnold networks. It is established that WWKAN provides better approximations of functions with multiscale components, because of the well-know localization property of wavelets. Moreover, warped wavelets avoid numerical errors due to the issues of traditional wavelet representation of irregularly spaced data. In addition, we prove a nonasymptotic log-minimax upper bound for the MISE for a large class of functions and the first result of this type for subexponential errors.

The bound obtained in Theorem \ref{thm:rate_wwavkan_adap} seems to apply for $n$ greater than a minimum value. Based on the simulation studies, the latter balances the sample size and variance of the errors. The direct comparison of KAN and WWKAN shows that each representation has its niche. The former performs better for small noise and smoother functions. On the other hand, WWKAN should be employed for noisier cases, smaller sample sizes, multiscale dynamics, and non-smooth functions. Finally, the stochastic distribution of the covariates do not affect much the results.

In the proofs of Theorems \ref{thm:rate_wwavkan} and \ref{thm:rate_wwavkan_adap}, we bound the complexity of this class of estimators when a warping in the inputs is applied in terms of the number of basis functions used to approximate each univariate function in Proposition \ref{prop:bound_complexity}. Also, we obtain a sharper inequality relating the oracle and least squares estimators, which is  generalized to handle model selection in Propositions \ref{prop:ineq_adap_conhecido} and \ref{prop:ineq_adap}. As a corollary, we obtain a result on the rate of convergence of warped wavelets with subexponential errors with level-threshold.

We propose a feed-forward neural network based on warped wavelets. The WWKAN representation is proven to achieve sharp MISE rates of convergence. Desirable theoretical properties are obtained for samples under different noisy degrees and varied smoothness. It is also an interesting feature here that WWKAN performs very well when some multiscaling is present. Given that a univariate representation of naturally multivariate functions may itself lead to some perceived multiscale behavior, that should provide WWKAN with an additional degree of generality.

\acks{This study was financed, in part, by the São Paulo Research Foundation (FAPESP), Brasil, Processes 2023/02538-0 and 2024/20120-5, and the National Council for Scientific and Technological Development (CNPq), Process 308757/2025-4.}

\appendix
\section{Proofs for Section \ref{sec:thms}}
\label{app:theorem}

In this appendix we prove Theorem \ref{thm:rate_wwavkan_adap} and Propositions \ref{prop:bound_complexity}, \ref{prop:rate_wwavkan_deep_hat} and \ref{prop:ineq_adap}.  We start by proving Theorem \ref{thm:rate_wwavkan_adap}. Then, we provide some definitions and results and then prove Proposition \ref{prop:bound_complexity}. In the sequence, we state some lemmas and prove Proposition \ref{prop:ineq_adap}. After this, we state some results from function analysis and wavelet theory, then prove Proposition \ref{prop:rate_wwavkan_deep_hat}.

\subsection{Proof of Theorem \ref{thm:rate_wwavkan_adap}}
We need Proposition \ref{prop:ineq_adap} to prove Theorem \ref{prop:ineq_adap}, which is stated for our case but can be easily adapted to other classes of functions. The proof of Proposition \ref{prop:ineq_adap} is provided in Appendix \ref{sec:prop_ineq_adap}.

\begin{proposition}\label{prop:ineq_adap}
Suppose that (A1) and (A2) hold and let $C_1'=128\sigma^2+(4B+2)\sigma,C_2'=4140B^4$ and $C_3'=6C_1'+9C_2'+21\sigma+129B$, $C$ the maximum value of the constant of \eqref{eq:bound_complex} and $\lambda_0=C(C_1'+C_2')$. If $\lambda\geq \lambda_0$, then
    $$\mathbb{E}\|f-\tilde{f}\|_2^2\leq \frac{2}{m_{\pmb{X}}} \min_{0\leq j \leq J}\left\{ M_{\pmb{X}}\inf_{h\in \mathcal{F}_j}\mathbb{E}\|f-h\|_2^2+\lambda\frac{2^j\log(n)}{n}\right\}+\frac{C_3'(1+\log(J+1))}{m_{\pmb{X}}n}.$$
\end{proposition}

We are ready to prove Theorem \ref{thm:rate_wwavkan_adap}.
\begin{proof}
As in the proof of Theorem \ref{thm:rate_wwavkan}, we start with an inequality that relates the MISE of the minimizer of the penalized loss and its infimum, provided by Proposition \ref{prop:ineq_adap}. Using Proposition \ref{prop:rate_wwavkan_deep_hat}, for a fixed $j$ we have that
$$ M_{\pmb{X}}\inf_{h\in \mathcal{F}_j}\mathbb{E}\|f-h\|_2^2+\lambda\frac{2^j\log(n)}{n}\leq C2^{-2js^{(2)}}+\lambda\frac{2^j\log(n)}{n}+Cn^{-1},$$
that is minimized by taking $$2^j\sim\left(\frac{n}{\log(n)}\right)^{1/(1+2s^{(2)})}$$
so that
\begin{align*}
    \mathbb{E}\|f-\tilde{f}^{\tilde{J}}\|_2^2&\leq C_4\left(\frac{n}{\log(n)}\right)^{-2s^{(2)}/(1+2s^{(2)})}+C_4\frac{\log(\log(n))}{n}+C_4n^{-1}\\&\leq C_5\left(\frac{n}{\log(n)}\right)^{-2s^{(2)}/(1+2s^{(2)})}
\end{align*}  
and the result follows.
\end{proof}

\subsection{Proof of Proposition \ref{prop:bound_complexity}}
We now introduce some definitions. According to \citet{anthony2009livro_nnlearning}, let $\mathcal{F}$ be a function set that maps from $\mathcal{X}$ to $\{0,1\}$ and $S=\{x_1,x_2, \ldots, x_m\}\subseteq \mathcal{X}$. Then, $S$ is shattered by $\mathcal{F}$ if $\{(f(x_1),\ldots,f(x_m)):f\in\mathcal{F}\}=\{0,1\}^m$. The VC-dimension of $\mathcal{F}$, $VCdim(\mathcal{F})$, is the maximum cardinality of $S$ such that $S$ is shattered by $\mathcal{F}$ and the growth function of $\mathcal{F}$, $\Pi_\mathcal{F}(m)$, is the maximum cardinality of $\{(f(x_1),\ldots,f(x_m)): f\in \mathcal{F}\}$ for all sets $S$ with cardinality $m$.

A generalization of VC-dimension is also given by \citet{anthony2009livro_nnlearning} to the case that $\mathcal{F}$ maps from $\mathcal{X}$ to $\mathbb{R}$. In this case, $S$ is pseudo-shattered by $\mathcal{F}$ if there exist $r_1,\ldots,r_m\in \mathbb{R}$ such that, for every $b\in\{0,1\}^m$ there is $f_b\in \mathcal{F}$ satisfying  $I(f_b(x_i)-r_i\geq 0)=b_i$ for all $i$. In addition, we say that $\mathcal{F}$ has pseudo-dimension $d$ if $d$ is the maximum cardinality of $S$ such that $S$ is pseudo-shattered by $\mathcal{F}$ and denote it by $Pdim(\mathcal{F})$. We now state some lemmas related to these concepts that are used later.

\begin{lemma}\citep[Thm. 3.7]{anthony2009livro_nnlearning} \label{lemma:vc_bound} Let $\mathcal{F}$ be a function class with $1\leq VCdim(\mathcal{F})=d\leq m$. Then $\Pi_\mathcal{F}(m)\leq(em/d)^d.$
\end{lemma}

\begin{lemma}\label{lemma:vc_ind} Let $\mathcal{F}$ be a class of functions that maps $\mathcal{X}$ to $\mathbb{R}$ and $\mathcal{F'}=\{I(f(.)\geq 0):f \in \mathcal{F}\}$. Then, $VCdim(\mathcal{F'})\leq Pdim(\mathcal{F}).$
\end{lemma}

\begin{proof}
By definition, if $S$ is shattered by $\mathcal{F}'$, then for every $b\in\{0,1\}^m$ there is $f_b\in \mathcal{F}$ such that $I(f_b(x_i)-0\geq 0)=b_i$ for all $i$. That is, $S$ is pseudo-shattered by $\mathcal{F}$ with $r_1=\ldots=r_m=0$ and $m\leq Pdim(\mathcal{F})$.
\end{proof}

\begin{lemma}\citep[Thm. 11.4]{anthony2009livro_nnlearning}\label{lemma:pdim_subset} If $\mathcal{F}$ is a vector space of real-valued functions, then $Pdim(\mathcal{F})= dim(\mathcal{F})$. 
\end{lemma}

\begin{lemma}\label{lemma:els_ind}
Let $w_1,w_2,\ldots,w_m\in\mathbb{R}^d, m\geq d\geq 1$. Then the set $$\mathcal{I} = \left\{\left(I\left(\sum_{j=1}^d w_{1j}\theta_j\geq 0\right), \ldots, I\left(\sum_{j=1}^d w_{mj}\theta_j\geq 0\right) \right):\theta\in\mathbb{R}^d\right\}$$ has at most $(em/d)^d$ elements.
\end{lemma}
\begin{proof}
Let $\mathcal{X} = \{1,\ldots,m\}$ and $f_\theta(s) = \sum_{j=1}^dw_{sj}\theta_j$ for $s\in \mathcal{X}$. Clearly, $\mathcal{F} = \{f_\theta:\theta\in\mathbb{R}^d\}$ is a vector space of real-valued functions on $\mathcal{X}$ with $dim(\mathcal{F})\leq d$ and Lemma \ref{lemma:pdim_subset} implies that $Pdim(\mathcal{F})\leq d$. Let $g_\theta(s)=I(f_\theta(s)\geq 0)$ and define $\mathcal{F}'=\{g_\theta:\theta \in \mathbb{R}^d\}$, so that $VCdim(\mathcal{F'})\leq d$ by Lemma \ref{lemma:vc_ind}. Since we obtain $\mathcal{I}$ by considering $\mathcal{F}'$ evaluated in $\mathcal{X}$, which has $m$ points, it follows that $|\mathcal{I}|\leq \Pi_\mathcal{F'}(m)\leq (em/d)^d$ by Lemma \ref{lemma:vc_bound}.
\end{proof}

We now prove Proposition \ref{prop:bound_complexity}.
\begin{proof}
Fix $\pmb{X}$ and $\mathcal{U} = (\pmb{X},\pmb{Z})$, and let $\mathcal{U}_l=\mathcal{U}$ for $l=1,\ldots, L-2$ and $\mathcal{U}_{L-1}=\pmb{X}$. For the sake of simplicity, we consider the non-normalized wavelet basis $\tilde{\psi}_{j,k}(x) = \psi(2^jx-k)$ and $\tilde{\phi}_{j,k}=\phi(2^jx-k)$, obtaining the coefficients $\tilde{c}_{j_0,k} = 2^{j_0/2}c_{j_0,k}$ and $\tilde{d}_{j,k} = 2^{j/2}d_{j,k}$. Also, we denote the transformed basis by
$$(\varphi_1,\ldots,\varphi_{2^{j_0}},\varphi_{2^{j_0}+1},\ldots\varphi_d)=(\tilde{\phi}_{j_0,0},\ldots,\tilde{\phi}_{j_0,2^{j_0}-1},\tilde{\psi}_{j_0,0},\ldots, \tilde{\psi}_{J,2^J-1}),$$ the transformed coefficient of $\varphi_j$ by $\theta_j$, $g_\theta = \sum_{j=1}^d\theta_j\varphi_j$ and $$\vartheta=[\theta_{l,q,i}]_{0\leq l\leq L-1,1\leq q \leq W+{l+1},1\leq i \leq W+{l}}.$$
In this way, we have $\|\varphi_i\|_\infty\leq B$ for all $i$ and the coefficients are uniformly bounded for a Besov function (see Lemma \ref{lemma:wav_besov}).

Define, for $\pmb{u}\in [0,1]^p$, the $i$-th component in the first layer $a_i^{(0)}(\pmb{u})=u_i$, the ECDF based on the auxiliary sample of the $i$-th component in the $(l+1)$-th layer $\hat{G}_{l,i}(t)=1/n \sum_{j=1}^nI(a_i^{(i)}(\pmb{Z}_j)\leq t)$, $a_q^{l+1}(\pmb{u})=\sum_{i=1}^{W_l}g_{\theta_{l,q,i}}(\hat{G}_{l,i}(a_i^{(i)}(\pmb{u})))$ and $f_\vartheta(\pmb{u})=a_1^{(L)}(\pmb{u})$. With this notation, every univariate function of WWKAN has the form $f_{l,q,i}=g_{\theta_{l,q,i}}\circ \hat{G}_{l,i}\in \mathcal{J}_n(C,\pmb{Z})$.

For $\pmb{u}\in \mathcal{U}$, let $r_{l,i}(\pmb{u})=n\hat{G}(a_i^{(i)}(\pmb{u}))$ the rank of $\pmb{u}$ in the $i$-th function of the $(l+1)-$th layer and $$\check{\pmb{\varphi}}^{(l)}(\pmb{u}) = (\varphi_1(r_{l,1}/n),\varphi_2(r_{l,1}/n),\ldots, \varphi_d(r_{l,1}/n), \varphi_1(r_{l,2}/n), \ldots, \varphi_d(r_{l,W_l}/n))\in \mathbb{R}^{dW_l}$$
the vector of the warped basis evaluated in these values.
Denoting $\vartheta_q^{(i)} = (\theta_{l,q,1}, \ldots, \theta_{l,q,W_l})\in \mathbb{R}^{dW_l},$ we have that $a_q^{(l+1)}(\pmb{u})=\sum_{j=1}^{dW_l}\vartheta_{q,j}^{(i)}\check{\pmb{\varphi}}_j^{(i)}(\pmb{u})$. That is, the ranks of the first layer don't depend on $\vartheta$ and, given $\pmb{X}$, $f_\vartheta$ only depends on $\pmb{r}^{(L-1)} = (r_{l-1,1},\ldots, r_{l-1,W_{L-1}})$.

For $1\leq l\leq L-1$, $1\leq q \leq W_l$ and $\pmb{u}\in \mathcal{U}_l$, we have that
\begin{align*}
    r_{l,q}(\pmb{u})&=n\hat{G}(a_q^{(l)}(\pmb{u}))=\left|\left\{k\leq n: a_q^{(l)}(\pmb{Z}_k)\leq a_q^{(l)}(\pmb{u}) \right\}\right|\\
    &=\left|\left\{k\leq n: \sum_{j=1}^{dW_{l-1}}\vartheta_{q,j}^{(l-1)}\left[\check{\pmb{\varphi}}_j^{(l-1)}(\pmb{Z}_k) - \check{\pmb{\varphi}}_j^{(l-1)}(\pmb{u})\right]\leq 0 \right\}\right|.
\end{align*}
Since $\check{\pmb{\varphi}}_j^{(l-1)}$ depends on $\vartheta$ only through $\pmb{r}^{(l-1)}$ and we take $\pmb{u}\in \mathcal{U}_l$, for a fixed $\pmb{r}^{(l-1)}$ we have that 
the vector $(r_{l,q}(\pmb{u}))_{\pmb{u}\in\mathcal{U}_l}$ is a function of $2nK_l$ indicator of functions in $\mathbb{R}^{dW_{l-1}}$. Therefore, by Lemma \ref{lemma:els_ind} (we can apply it because $2nK_l>n^2\geq dW_{l-1}$) there are at most $[2enK_l/(dW_{l-1})]^{dW_{l-1}}$ elements in it and at most $[2enK_l/(dW_{l-1})]^{dW_{l-1}W_l}$ elements in $\pmb{r}^{(i)}$ because the coefficients $\theta_q^{(l-1)}$ are disjoint for different values of $q$.

Let $\mathcal{R}_l = \{\pmb{r}^{(i)}(\vartheta)\}$. We have that $|\mathcal{R}_0|=1$ and we just showed that 
$$|\mathcal{R}_l|\leq |\mathcal{R}_{l-1}|\left(\frac{2enK_l}{dW_{l-1}}\right)^{dW_{l-1}W_l}$$
so that
$$|\mathcal{R}_{L-1}|\leq \prod_{l=1}^{L-1}\left(\frac{2enK_l}{dW_{l-1}}\right)^{dW_{l-1}W_l}.$$

For the sake of simplicity, we consider the transformed coefficients to be in $[-C,C]$, instead of the interval depending on $j$. Let $M=\left\lceil{CdW_{L-1}B}/{\delta}\right\rceil$ and, for $s=1,\ldots,M$, $A_s=[-C+2(s-1)C/M,-C+2sC/M]$ and its midpoint $\gamma_s=-C+(2s-1)C/M$. Define $\Gamma = \{\gamma_1,\ldots,\gamma_M\}^{dW_{L-1}}\subset [-C,C]^{dW_{L-1}}$ that satisfies $|\Gamma|=M^{dW_{L-1}}$ and for every $\theta\in [-C,C]^{dW_{L-1}}$, there is $\pmb{\theta}'\in\Gamma$ such that $\|\pmb{\theta}-\pmb{\theta}'\|_\infty\leq C/M$. For each $\pmb{r}\in\mathcal{R}_{L-1},$ fix $\vartheta^{\pmb{r}}$ with these ranks. Since the ranks don't depend on $\pmb{\theta}^{(L-1)}$, $\pmb{r}$ doesn't change if we replace $\pmb{\theta}_1^{(L-1)}$ by $\pmb{\theta}'\in\Gamma$ in $\vartheta^{\pmb{r}}$. Therefore, for any $f_\vartheta\in\mathcal{F}(C, \pmb{Z}, \pmb{W})$ with ranks $\pmb{r}$, if we choose $\pmb{\theta}'\in\Gamma$ as the closest to $\pmb{\theta}_1^{(L-1)}$ and use it to define the function $f_{\vartheta'}$, it follows that
\begin{align*}
|f_\vartheta(\pmb{X}_i)-f_{\vartheta'}(\pmb{X}_i)|&=\left|\sum_{j=1}^{dW_{L-1}}\left[\pmb{\theta}_{1,j}^{(L-1)}-\pmb{\theta}_{j}'\right]\check{\pmb{\varphi}}_{\pmb{r}}(\pmb{X}_i)\right|\leq \|\pmb{\theta}_1^{(L-1)}-\pmb{\theta}'\|_\infty\sum_{j=1}^{dW_{L-1}}|\check{\pmb{\varphi}}_{\pmb{r}}(\pmb{X}_i)|\\
&\leq \frac{C}{M}dW_{L-1}B\leq \delta.
\end{align*}
Since there are $|\mathcal{R}_{L-1}|$ possible ranks $\pmb{r}$, we have that
$$N_n(\delta,\mathcal{F}_{n,J}(C, \pmb{Z}, \pmb{W})\leq |\mathcal{R}_{L-1}||\Gamma|\leq \prod_{l=1}^{L-1}\left(\frac{2enK_l}{dW_{l-1}}\right)^{dW_{l-1}W_l} M^{dW_{L-1}}$$
and the result follows.
\end{proof}

\subsection{Proof of Proposition \ref{prop:ineq_adap}}\label{sec:prop_ineq_adap}
In this section, we prove Proposition \ref{prop:ineq_adap} and briefly discuss the modifications needed to prove Proposition \ref{prop:ineq_adap_conhecido}. We need some lemmas to do it. Lemma \ref{lemma:ineq_ex} is originally stated for a different covering number, but it is no greater than the one we wrote in the right hand side. We denote the empirical squared loss by $\|f\|_n^2=\sum_{i=1}^nf(\pmb{X}_i)^2/n$, the empirical norms for $\pmb{x}\in\mathcal{X}^n$ by $\|f\|_{r,\pmb{x}}=(\sum_{i=1}^n|f(\pmb{x}_i)|^r/n)^{1/r}$ and $\|f\|_{\infty,\pmb{x}}=\max_{1\leq i\leq n}|f(\pmb{x}_i)|$, and $\lambda_n=\lambda\log(n)/n$. We also denote the expectation in $\pmb{X}$ by $\mathbb{E}_{\pmb{X}}(f)=\int fdF_{\pmb{X}}$ when necessary to avoid ambiguity.

\begin{lemma}(Bernstein Inequality, see \citealp[Thm. 2.10]{boucheron_conc_ineq}) \label{lemma:bernstein}
Let $X_1,X_2, \ldots,$ $X_n$ be i.i.d random variables and $S=\sum_{i=1}^n(X_i-\mathbb{E}(X_i))$. Assume there are $v,c\in\mathbb{R}^+$ such that $\sum_{i=1}^n\mathbb{E}(X_i^2)\leq v$ and $\sum_{i=1}^n\mathbb{E}(\max(X_i,0)^r)\leq r!vc^{r-2}/2$ for all integers $r\geq 3$. Then, for all $t>0$,
$$P(S\geq \sqrt{2vt}+ct)\leq e^{-t}.$$
\end{lemma}

\begin{lemma}\citep[Them 11.4]{gyorfi2002distribution_free}\label{lemma:ineq_ex} Assume that $Y$ is a random variable such that $|Y|\leq B$ a.s., $B\geq1$ and let $m(\pmb{x})=\mathbb{E}(Y|\pmb{X}=\pmb{x})$. Let $\mathcal{F}$ be a set of functions such that if $f\in \mathcal{F}$, then $f:\mathbb{R}^p\to\mathbb{R}$ and $\|f\|_\infty\leq B$. Then, for each $n\geq 1$
\begin{align*}
    P(&\exists f\in \mathcal{F}:\mathbb{E}|f(\pmb{X})-Y|^2-\mathbb{E}|m(\pmb{X})-Y|^2-\frac{1}{n}\sum_{i=1}^n(|f(\pmb{X}_i)-Y_i|^2-|m(\pmb{X}_i)-Y_i|^2)\geq \\
    &\epsilon(\alpha+\beta+\mathbb{E}|f(\pmb{X})-Y|^2-\mathbb{E}|m(\pmb{X})-Y|^2)\leq 14N_n\left(\frac{\beta\epsilon}{40B},\mathcal{F}\right)\exp\left(\frac{-\epsilon^2(1-\epsilon)\alpha n}{214(1+\epsilon)B^4}\right)
\end{align*}
where $\alpha,\beta>0$ and $0<\epsilon\leq 1/2.$
\end{lemma}

\begin{lemma}\label{lemma:bound_noise}
Let $g$ fixed such that $\|g\|_\infty\leq B, \epsilon>0,t\geq0$ and $t_j=C2^j\log(n)+\log(J+1) + t.$ There is a set $\tilde{\Omega}$ with $P(\tilde{\Omega})\geq 1-e^{-t}$ such that
$$\frac{2}{n}\sum_{i=1}^n\varepsilon_i(\tilde{g}(\pmb{X}_i)-g(\pmb{X}_i)) \leq \epsilon\|\tilde{g}-g\|_n^2+\frac{C_1't_j}{n}+\frac{4\sigma + 2\|\varepsilon\|_n}{n}$$
holds simultaneously for every $j=0,1,\ldots,J$ and $\tilde{g}\in \mathcal{F}_j,$ and $C_1'=8\sigma^2/\epsilon+(4B+2)\sigma$ is the same constant of Proposition \ref{prop:ineq_adap}.
\end{lemma}
\begin{proof}
Condition in $\pmb{X}=\pmb{x}$ and denote the vector of values of $g$ evaluated in $\pmb{x}$ by $g_{\pmb{x}}=g(\pmb{x}) = (g(\pmb{x}_1),\ldots, g(\pmb{x}_n)).$ By the bound on the covering number of $\mathcal{F}_j$ from \eqref{eq:bound_complex}, for each $j$ there is $\mathcal{V}_j\subset[-B,B]^n$ such that $|\mathcal{V}_j|\leq n^{C_02^j}$ and for all $\tilde{g}\in \mathcal{F}_{j}$ there exists $f_j^*\in \mathcal{V}_j$ satisfying $\|\tilde{g}-f_j^*\|_{2,\pmb{x}}\leq \|\tilde{g}-f_j^*\|_{\infty,\pmb{x}}\leq1/n.$

Let $w\in \mathbb{R}^n$ with $\|w\|_\infty\leq 2B$ and $\xi_i=w_i\varepsilon_i.$ Since $\varepsilon_i$ is subexponential, we have that $\mathbb{E}|\varepsilon_i|^r\leq 2r!\sigma^r.$ Therefore,
$$\sum_{i=1}^n\mathbb{E}(\xi_i^2)=\sum_{i=1}^n\mathbb{E}(w_i^2\varepsilon_1^2)\leq 4\sigma^2\|w\|_2^2=v$$ and, for $r\geq 3,$
\begin{align*}
    \sum_{i=1}^n\mathbb{E}(\max\{\xi_i,0\}^r)&=\sum_{i=1}^n\mathbb{E}(\max\{w_i\varepsilon_1,0\}^r)\leq 2\sigma^rr!\sum_{i=1}^n|w_i|^2|w_i|^{r-2}\leq 2\sigma^rr!(2B)^{r-2}\|w\|_2^2\\&=\frac{r!}{2}v(2B\sigma)^{r-2}.
\end{align*}
By Lemma \ref{lemma:bernstein} with $c=2B\sigma$, it follows that
\begin{align}\label{eq:ineq_bern_xi}
    P\left(\sum_{i=1}^n w_i\varepsilon_i\geq \sqrt{2vt} + ct \right)=P\left(\sum_{i=1}^n w_i\varepsilon_i\geq 2\sigma\|w\|_2\sqrt{2t} + 2B\sigma t \right)\leq e^{-t}.
\end{align}

For $w=f_j^*-g_{\pmb{x}}$ and $t=t_j$, we have that $\|w\|_\infty\leq 2B$, so let $\tilde{\Omega}_j$ be the event in which $\sum_{i=1}^n w_i\varepsilon_i< 2\sigma\|w\|_2\sqrt{2t_j} + 2B\sigma t_j$ holds for all $f_j^*\in \mathcal{V}_j.$ Then, for each $j=0,1,\ldots,J,$
$$P\left(\tilde{\Omega}_j^C\right)\leq n^{C_02^j}e^{-t_j}=n^{C_02^j}\frac{n^{-C_02^j}e^{-t_j}}{J+1}=\frac{e^{-t_j}}{J+1}.$$
Let $\tilde{\Omega} = \cap_{j=0}^J\tilde{\Omega}_j.$ Then, $P\left(\tilde{\Omega}^C\right)\leq e^{-t}.$ In addition, in $\tilde{\Omega}$, given $j$ and $\tilde{g}\in \mathcal{F}_j$ take $f^*_j$ and $w$ as before and let $u=\tilde{g}(\pmb{x})-g(\pmb{x}).$ Since $u$ and $w$ are vectors we have that 
$$\|u-w\|_2=\sqrt{n}\|u-w\|_{2,\pmb{x}}\leq n^{-1/2}.$$
By Cauchy-Schwarz,
\begin{align*}
\sum_{i=1}^n\varepsilon_i(u_i-w_i)\leq \|\varepsilon\|_2\|u-w\|_2\leq n^{-1/2}\|\varepsilon\|_2=\|\varepsilon\|_n
\end{align*}
and it follows that
\begin{align*}
    \sum_{i=1}^n\varepsilon_i u_i&=\sum_{i=1}^n\varepsilon_i (u_i-w_i)+\sum_{i=1}^n\varepsilon_i w_i\leq \|\varepsilon\|_n +2\sigma \|w\|_2\sqrt{2t_j}+2B\sigma t_j\\
    &\leq \|\varepsilon\|_n +2\sigma \|w-u+u\|_2\sqrt{2t_j}+2B\sigma t_j\\
    &\leq \|\varepsilon\|_n +2\sigma (\|u\|_2+n^{-1/2})\sqrt{2t_j}+2B\sigma t_j\\
    &=\|\varepsilon\|_n +2\sigma (\sqrt{n}\|\tilde{g}-g\|_n+n^{-1/2})\sqrt{2t_j}+2B\sigma t_j.
\end{align*}

Therefore,
\begin{align*}
    \frac{2}{n}\sum_{i=1}^n\varepsilon_i u_i&\leq 4\sigma \sqrt{\frac{{2t_j}}{{n}}}\|\tilde{g}-g\|_n+4\sigma {\frac{\sqrt{2t_j}}{{n}^{3/2}}}+\frac{4B\sigma t_j}{n}+\frac{2}{n}\|\varepsilon\|_n.
\end{align*}
Using the inequalities $ab\leq \epsilon a^2+b^2/(4\epsilon)$ in the first term and $\sqrt{ab}\leq (a+b)/2$ with $a=t_j/n$ and $b=2n^{-2}$, it follows that
\begin{align*}
    \frac{2}{n}\sum_{i=1}^n\varepsilon_i u_i&\leq \epsilon\|\tilde{g}-g\|_n^2+8\sigma^2 \frac{{t_j}}{\epsilon{n}}+2\sigma\frac{t_j}{n}+ \frac{4\sigma}{n}+\frac{4B\sigma t_j}{n}+\frac{2}{n}\|\varepsilon\|_n\\
    &=\epsilon\|\tilde{g}-g\|_n^2+\left(\frac{8\sigma^2}{\epsilon}+4B\sigma+2\sigma\right)\frac{t_j}{n}+\frac{4\sigma + 2\|\varepsilon\|_n}{n}.
\end{align*}
\end{proof}

\begin{lemma}\label{lemma:ineq_norms}Let $\epsilon\in(0,1/2],t\geq0$ and 
$t_j=C2^j\log(n)+\log(J+1)+t$. There exists $\hat{\Omega}$ with $P(\hat{\Omega})\geq 1-e^{-t}$ in which, for all $j=0,1,\ldots ,J$ and $g\in\mathcal{F}_j$,
$$\mathbb{E}_{\pmb{X}}|f(\pmb{X})-g(\pmb{X})|^2\leq \frac{\|f-g\|_n^2}{1-\epsilon}+\frac{214(1+\epsilon)B^4}{\epsilon(1-\epsilon)^2}\left(\frac{t_j+\log(14)}{n}\right)+\frac{40B}{(1-\epsilon)n}.$$
\end{lemma}
\begin{proof}
By Lemma \ref{lemma:ineq_ex} with $Y=f(\pmb{X})$, $m=f$ and $\mathcal{F}=\mathcal{F}_j$, we have that  
\begin{align*}
    &P\Big(\exists g\in \mathcal{F}_j:\mathbb{E}_{\pmb{X}}|f(\pmb{X})-g(\pmb{X})|^2-\mathbb{E}_{\pmb{X}}|f(\pmb{X})-f(\pmb{X})|^2-(\|g-f\|_n^2-\|f-f\|_n^2)\geq \\
&\qquad\epsilon(\alpha+\beta+\mathbb{E}_{\pmb{X}}|f(\pmb{X})-g(\pmb{X})|^2)\Big)\\
   &=P\Big(\exists g\in \mathcal{F}_j:\mathbb{E}_{\pmb{X}}|f(\pmb{X})-g(\pmb{X})|^2-\|g-f\|_n^2\geq
\epsilon(\alpha+\beta+\mathbb{E}_{\pmb{X}}|f(\pmb{X})-g(\pmb{X})|^2)\Big)\\
&\leq 14N_n\left(\frac{\beta\epsilon}{40B},\mathcal{F}_j\right)\exp\left(\frac{-\epsilon^2(1-\epsilon)\alpha n}{214(1+\epsilon)B^4}\right)
\end{align*}
Choosing $\beta=40B/(\epsilon n)$ such that $\beta\epsilon/(40B)=1/n$, we have that 
\begin{align*}
    P\Bigg(&\exists g\in \mathcal{F}_j:\mathbb{E}_{\pmb{X}}|f(\pmb{X})-g(\pmb{X})|^2-\|g-f\|_n^2\geq \\
&\epsilon\left(\alpha+\frac{40B}{\epsilon n}+\mathbb{E}_{\pmb{X}}|f(\pmb{X})-g(\pmb{X})|^2\right)\Bigg)\leq 14N_n\left(\frac{1}{n},\mathcal{F}_j\right)\exp\left(\frac{-\epsilon^2(1-\epsilon)\alpha n}{214(1+\epsilon)B^4}\right)\\
&\leq 14n^{C2^j}\exp\left(\frac{-\epsilon^2(1-\epsilon)\alpha n}{214(1+\epsilon)B^4}\right).
\end{align*}
Also, choosing $\alpha$ such that 
$$\frac{\epsilon^2(1-\epsilon)\alpha n}{214(1+\epsilon)B^4}=t_j+\log(14),$$
so that
\begin{align*}
    P\Bigg(&\exists g\in \mathcal{F}_j:\mathbb{E}_{\pmb{X}}|f(\pmb{X})-g(\pmb{X})|^2-\|g-f\|_n^2\geq \\
&\epsilon\left(\frac{214(1+\epsilon)B^4(t_j+\log(14))}{\epsilon^2(1-\epsilon) n}+\frac{40B}{\epsilon n}+\mathbb{E}_{\pmb{X}}|f(\pmb{X})-g(\pmb{X})|^2\right)\Bigg)\\
&\leq 14n^{C2^j}\exp\left(-t_j-\log(14)\right)=\frac{e^{-t}}{J+1}.
\end{align*}
So defining the events for $j=0,1,\ldots,J$
\begin{align*}
\hat{\Omega}_j=\Bigg\{&\forall g\in \mathcal{F}_j:\mathbb{E}_{\pmb{X}}|f(\pmb{X})-g(\pmb{X})|^2-\|g-f\|_n^2< \\
&\epsilon\left(\frac{214(1+\epsilon)B^4(t_j+\log(14))}{\epsilon^2(1-\epsilon) n}+\frac{40B}{\epsilon n}+\mathbb{E}_{\pmb{X}}|f(\pmb{X})-g(\pmb{X})|^2\right)\Bigg\}
\end{align*}
it follows that $\hat{\Omega} =\cap_{j=0}^J\hat{\Omega}_j$ satisfies $P(\hat{\Omega}^C)\leq e^{-t}.$ Since in $\hat{\Omega}_j$
$$\mathbb{E}_{\pmb{X}}|f(\pmb{X})-g(\pmb{X})|^2-\|g-f\|_n^2<
\epsilon\left(\alpha+\beta+\mathbb{E}_{\pmb{X}}|f(\pmb{X})-g(\pmb{X})|^2\right),$$
we have that
$$(1-\epsilon)\mathbb{E}_{\pmb{X}}|f(\pmb{X})-g(\pmb{X})|^2<\|g-f\|_n^2+
\epsilon\left(\alpha+\beta\right).$$
That is,
$$\mathbb{E}_{\pmb{X}}|f(\pmb{X})-g(\pmb{X})|^2<\frac{\|g-f\|_n^2}{1-\epsilon}+
\frac{\epsilon}{1-\epsilon}\left(\alpha+\beta\right)$$
as desired, because
$$\frac{\epsilon}{1-\epsilon}\left(\alpha+\beta\right)=\frac{214(1+\epsilon)B^4(t_j+\log(14))}{\epsilon(1-\epsilon)^2 n}+\frac{40B}{(1-\epsilon) n}$$
\end{proof}

We are ready to prove Proposition \ref{prop:ineq_adap}.

\begin{proof}
Fix $j^*\in\{0,1,\ldots,J\}$, $f^*\in \mathcal{F}_{j^*}$ and $t\geq 0$, and let $\Omega=\hat{\Omega}\cap \tilde{\Omega}$, with $\hat{\Omega}$ and $ \tilde{\Omega}$ defined in Lemmas \ref{lemma:bound_noise} and \ref{lemma:ineq_norms}, so that $P(\Omega^C)\leq 2e^{-t}$. We now restrict us to $\Omega$, so the following holds in $\Omega$.

For all $f^*\in\mathcal{F}_{j^*}$ fixed, we have that 
$$\frac{1}{n}\sum_{i=1}^n(Y_i-\tilde{f}(\pmb{X}_i))^2 + \lambda_n2^{\tilde{J}}\leq \frac{1}{n}\sum_{i=1}^n(Y_i-f^*(\pmb{X}_i))^2 + \lambda_n2^{j^*}.$$
Since $Y_i=f(\pmb{X}_i)+\varepsilon_i,$ it follows that 
\begin{align*}
    \sum_{i=1}^n(Y_i-\tilde{f}(\pmb{X}_i))^2&=\sum_{i=1}^n(\varepsilon_i+f(\pmb{X}_i)-\tilde{f}(\pmb{X}_i))^2\\
    &=\sum_{i=1}^n\varepsilon_i^2+\sum_{i=1}^n(f(\pmb{X}_i)-\tilde{f}(\pmb{X}_i))^2+2\sum_{i=1}^n\varepsilon_i(f(\pmb{X}_i)-\tilde{f}(\pmb{X}_i))
\end{align*}
and the same is true replacing $\tilde{f}$ by $f^*$, so that the inequality becomes

\begin{align*}
    \frac{1}{n}&\left[\sum_{i=1}^n(f(\pmb{X}_i)-\tilde{f}(\pmb{X}_i))^2+2\sum_{i=1}^n\varepsilon_i(f(\pmb{X}_i)-\tilde{f}(\pmb{X}_i))\right] + \lambda_n2^{\tilde{J}}\leq\\
    &\qquad\qquad\leq\frac{1}{n}\left[\sum_{i=1}^n(f(\pmb{X}_i)-f^*(\pmb{X}_i))^2+2\sum_{i=1}^n\varepsilon_i(f(\pmb{X}_i)-f^*(\pmb{X}_i))\right]  + \lambda_n2^{j^*}
\end{align*}
or
\begin{align}\label{eq:ineq_or_other}
    \|f-\tilde{f}\|_n^2 +\lambda_n2^{\tilde{J}}\leq \|f-f^*\|_n^2+\frac{2}{n}\sum_{i=1}^n\varepsilon_i(\tilde{f}(\pmb{X}_i)-f^*(\pmb{X}_i))  + \lambda_n2^{j^*}.
\end{align}
Since Lemma \ref{lemma:bound_noise} holds for all pairs $(j,\tilde{g})$, it holds for $(\tilde{J},\tilde{f})$ and $g=f^*$. Therefore,
\begin{align}\label{eq:ineq_or_other2}
    \|f-\tilde{f}\|_n^2 +\lambda_n2^{\tilde{J}}\leq \|f-f^*\|_n^2+\epsilon\|\tilde{f}-f^*\|_n^2+\frac{C_1't_{\tilde{J}}}{n}+\frac{4\sigma + 2\|\varepsilon\|_n}{n} + \lambda_n2^{j^*}.
\end{align}
Using the inequality $(a+b)^2\leq (1+\theta)a^2+(1+\theta^{-1})b^2$ with $\theta=\sqrt{\epsilon}$, we have that
$$\|\tilde{f}-f^*\|_n^2= \|(\tilde{f}-f)-(f^*-f)\|_n^2\leq (1+\sqrt{\epsilon})\|\tilde{f}-f\|_n^2+(1+\epsilon^{-1/2})\|{f}-f^*\|_n^2$$
so \eqref{eq:ineq_or_other2} becomes
\begin{align}\label{eq:ineq_or_other3}
    (1-\epsilon-\epsilon^{3/2})\|f-\tilde{f}\|_n^2 +\lambda_n2^{\tilde{J}}\leq (1+\epsilon+\sqrt{\epsilon})\|f-f^*\|_n^2 +\frac{C_1't_{\tilde{J}}}{n}+\frac{4\sigma+2\|\varepsilon\|_n}{n}+ \lambda_n2^{j^*},
\end{align}
where $1-\epsilon-\epsilon^{3/2}>0$ because $\epsilon\in[0,1/2)$.

By Lemma \ref{lemma:ineq_norms} with $g=\tilde{f}$ and $j=\tilde{J}$, we have for $\epsilon\in(0,1/2]$

$$\mathbb{E}_{\pmb{X}}|f(\pmb{X})-\tilde{f}(\pmb{X})|^2 \leq \frac{\|f-\tilde{f}\|_n^2}{1-\epsilon}+\frac{214(1+\epsilon)B^4}{\epsilon(1-\epsilon)^2}\left(\frac{t_{\tilde{J}}+\log(14)}{n}\right)+\frac{40B}{(1-\epsilon)n}.$$

We do not optimize the constants, but taking $\epsilon= 1/16$ allows some simplifications. In this case, 
$$\frac{214(1+\epsilon)B^4}{\epsilon(1-\epsilon)^2}\leq 4140B^4=C_2'\text{ and } \frac{40B}{1-\epsilon}\leq 43B,$$
so that
\begin{align}\label{eq:E_X}
    \mathbb{E}_{\pmb{X}}|f(\pmb{X})-\tilde{f}(\pmb{X})|^2 \leq \frac{\|f-\tilde{f}\|_n^2}{1-\epsilon}+C_2'\left(\frac{t_{\tilde{J}}+\log(14)}{n}\right)+\frac{43B}{n}.
\end{align}

Since $t_{\tilde{J}}=C2^{\tilde{J}}\log(n)+\log(J+1)+t$, we also have that letting $\gamma_1=CC_1'/\lambda$ and $\gamma_2=CC_2'/\lambda$
$$\frac{C_1't_{\tilde{J}}}{n}=\frac{CC_1'2^{\tilde{J}}\log(n)}{n}+\frac{C_1'(\log(J+1)+t)}{n}=\gamma_1\lambda_n2^{\tilde{J}}+\frac{C_1'(\log(J+1)+t)}{n}$$
and
$$\frac{C_2'(t_{\tilde{J}}+\log(14))}{n}=\gamma_2\lambda_n2^{\tilde{J}}+\frac{C_2'(\log(J+1)+\log(14)+t)}{n}.$$
Applying these equalities, \eqref{eq:ineq_or_other3} becomes
\begin{align*}
    &(1-\epsilon-\epsilon^{3/2})\|f-\tilde{f}\|_n^2 +\lambda_n2^{\tilde{J}}\leq\\ &\quad\leq(1+\epsilon+\sqrt{\epsilon})\|f-f^*\|_n^2 +\gamma_1\lambda_n2^{\tilde{J}}+\frac{C_1'(\log(J+1)+t)}{n}+\frac{4\sigma+2\|\varepsilon\|_n}{n}+ \lambda_n2^{j^*}.
\end{align*}
 or
\begin{align*}
    \|f-\tilde{f}\|_n^2 \leq&\frac{1}{1-\epsilon-\epsilon^{3/2}}\Bigg[(1+\epsilon+\sqrt{\epsilon})\|f-f^*\|_n^2 +(\gamma_1-1)\lambda_n2^{\tilde{J}}+\\ &+\frac{C_1'(\log(J+1)+t)+4\sigma+2\|\varepsilon\|_n}{n}+ \lambda_n2^{j^*}\Bigg]
\end{align*}
and \eqref{eq:E_X} becomes
\begin{align}\label{eq:E_X2}
    \mathbb{E}_{\pmb{X}}|f(\pmb{X})-\tilde{f}(\pmb{X})|^2 \leq \frac{\|f-\tilde{f}\|_n^2}{1-\epsilon}+\gamma_2\lambda_n2^{\tilde{J}}+\frac{C_2'(\log(J+1)+\log(14)+t)+43B}{n}.
\end{align}

Substituting in \eqref{eq:E_X2}, we have that
\begin{align*}
    \mathbb{E}_{\pmb{X}}|f(\pmb{X})-\tilde{f}(\pmb{X})|^2 \leq& \gamma_3\|f-f^*\|_n^2+\frac{\lambda_n2^{j^*}}{(1-\epsilon)(1-\epsilon-\epsilon^{3/2})}+\\
    &\qquad+\left[\gamma_2+\frac{\gamma_1-1}{(1-\epsilon)(1-\epsilon-\epsilon^{3/2})}\right]\lambda_n2^{\tilde{J}}+R
\end{align*}
where
$$\gamma_3=\frac{1+\epsilon+\epsilon^{1/2}}{(1-\epsilon)(1-\epsilon-\epsilon^{3/2})}$$
and
$$R=\frac{C_1'(\log(J+1)+t)+4\sigma+2\|\varepsilon\|_n}{(1-\epsilon)(1-\epsilon-\epsilon^{3/2})n}+\frac{C_2'(\log(J+1)+\log(14)+t)+43B}{n}.$$

Since $(1-\epsilon)(1-\epsilon-\epsilon^{3/2})\leq 1$ and for $\lambda\geq \lambda_0=C(C_1'+C_2')$ we have that 
$$\gamma_1=\frac{CC_1'}{\lambda}\leq \frac{CC_1'}{C(C_1'+C_2')}\leq 1$$
and
$$\gamma_1+\gamma_2\leq 1\iff \frac{C(C_1'+C_2')}{\lambda}\leq 1\iff \lambda\geq \lambda_0,$$
so that for $\lambda\geq \lambda_0$
$$\gamma_2+\frac{\gamma_1-1}{(1-\epsilon)(1-\epsilon-\epsilon^{3/2})}\leq \gamma_2+\gamma_1-1\leq 0$$
and 
\begin{align*}
    \mathbb{E}_{\pmb{X}}|f(\pmb{X})-\tilde{f}(\pmb{X})|^2 \leq& \gamma_3\|f-f^*\|_n^2+\frac{\lambda_n2^{j^*}}{(1-\epsilon)(1-\epsilon-\epsilon^{3/2})}+R.
\end{align*}

Since $\epsilon= 1/16, \epsilon^{1/2}= 1/4$ and $1+\epsilon+\epsilon^{1/2}= 1+5/16.$ Also, $(1-\epsilon)(1-\epsilon-\epsilon^{3/2})= (1-1/16)(1-1/16-1/64)>55/64>1/1.17$, so that
$$\gamma_3=\frac{1+\epsilon+\epsilon^{1/2}}{(1-\epsilon)(1-\epsilon-\epsilon^{3/2})}\leq\frac{84}{55}\leq 2.$$
In addition, since $\log(J+1)+t\leq (1+\log(J+1))(1+t)$ and $1<\log(14)<3$, then $\log(14)+\log(J+1)+t\leq \log(14)(1+\log(J+1))(1+t)$ and
\begin{align*}
    R&\leq\frac{1.17C_1'(\log(J+1)+t)+4.68\sigma+2.34\|\varepsilon\|_n}{n}+\frac{C_2'(\log(J+1)+3+t)+43B}{n}\\
    &\leq\frac{(1+\log(J+1))(t+1)}{n}\left[1.17C_1'+3C_2'+4.68\sigma+43B\right]+\frac{2.34\|\varepsilon\|_n}{n}\\
    &\leq \frac{(C_3'-6\sigma)(1+\log(J+1))(1+t)}{3n}+\frac{3\|\varepsilon\|_n}{n}.
\end{align*}

Since this holds in $\Omega,$ with probability at least $1-2e^{-t}$
$$    \mathbb{E}_{\pmb{X}}|f(\pmb{X})-\tilde{f}(\pmb{X})|^2 \leq 2(\|f-f^*\|_n^2+\lambda_n2^{j^*})+\frac{(C_3'-6\sigma)(1+\log(1+J))(1+t)}{3n}+\frac{3\|\varepsilon\|_n}{n}.$$
Let 
$$W=\max\left\{\mathbb{E}_{\pmb{X}}|f(\pmb{X})-\tilde{f}(\pmb{X})|^2 - 2(\|f-f^*\|_n^2+\lambda_n2^{j^*})-\frac{3\|\varepsilon\|_n}{n},0\right\}.$$
Then,
$$P\left(W>\frac{(C_3'-6\sigma)(1+\log(1+J))(1+t)}{3n}\right)\leq 2e^{-t}$$
so that
\begin{align*}
    \mathbb{E}W&=\int_0^\infty P(W>w)dw\\
    &=\int_0^\frac{(C_3'-6\sigma)(1+\log(1+J))}{3n}P(W>w)dw+\int_\frac{(C_3'-6\sigma)(1+\log(1+J))}{3n}^\infty P(W>w)dw\\
    &\leq \frac{(C_3'-6\sigma)(1+\log(1+J))}{3n}+\\
    &\qquad+\frac{(C_3'-6\sigma)(1+\log(1+J))}{3n}\int_0^\infty P\left(W>\frac{(C_3'-6\sigma)(1+\log(1+J))(1+t)}{3n}\right)dt\\
    &\leq \frac{(C_3'-6\sigma)(1+\log(1+J))}{3n} +\\
    &\qquad+\frac{(C_3'-6\sigma)(1+\log(1+J))}{3n}\int_0^\infty 2e^{-t}dt=\frac{(C_3'-6\sigma)(1+\log(1+J))}{n}.
\end{align*}
Also, by Jensen $\mathbb{E}\|\varepsilon\|_n\leq (\mathbb{E}\|\varepsilon\|_n^2)^{1/2}\leq 2\sigma.$ Therefore,
$$\mathbb{E}[\mathbb{E}_{\pmb{X}}|f(\pmb{X})-\tilde{f}(\pmb{X})|^2]\leq 2 \mathbb{E}[\mathbb{E}_{\pmb{X}}|f(\pmb{X})-f^*(\pmb{X})|^2]+2\lambda\frac{2^{j^*}\log(n)}{n}+\frac{C_3'(1+\log(J+1))}{n}.$$
Since $m_{\pmb{X}}\leq g_{\pmb{X}}(x)\leq M_{\pmb{X}}$, we have that
$m_{\pmb{X}}\|f-\tilde{f}\|_2^2\leq \mathbb{E}_{\pmb{X}}|f(\pmb{X})-\tilde{f}(\pmb{X})|^2$ and $\mathbb{E}_{\pmb{X}}|f(\pmb{X})-f^*(\pmb{X})|^2\leq M_{\pmb{X}}\|f-f^*\|_2^2$, so that
$$m_{\pmb{X}}\mathbb{E}\|f-\tilde{f}\|_2^2\leq 2 M_{\pmb{X}}\mathbb{E}\|f-f^*\|_2^2+2\lambda\frac{2^{j^*}\log(n)}{n}+\frac{C_3'(1+\log(J+1))}{n}.$$
Taking $(j^*,f^*)$ such that

$$M_{\pmb{X}}\mathbb{E}\|f-f^*\|_2^2+2\lambda\frac{2^{j^*}\log(n)}{n} =  \min_{0\leq j \leq J}\left\{M_{\pmb{X}} \inf_{h\in \mathcal{F}_j}\mathbb{E}\|f-h\|_2^2+2\lambda\frac{2^j\log(n)}{n}\right\}$$
and dividing by $m_{\pmb{X}}$, the result follows.
\end{proof}

We now discuss the modifications needed to prove Proposition \ref{prop:ineq_adap_conhecido}. First, since it uses the least squares estimator, so all the penalization terms of the form $\lambda_n2^j$ are not needed. Also, $j$ is known so $J+1$ is replaced by 1 and $C2^j\log(n)$ is replaced by $\log(N_{n}(1/n,\mathcal{F}_j))$. The other steps remain valid and the result follows.

\subsection{Proof of Proposition \ref{prop:rate_wwavkan_deep_hat}}
In this subsection, we present inclusions of the spaces introduced in Section \ref{sec:background} and a result with the rate of convergence of the oracle estimator for an univariate function. After this, we prove a lemma that is a particular case of Proposition \ref{prop:rate_wwavkan_deep_hat} and discuss how to generalize it.

\begin{lemma}\citep[Thm. 2.7.1]{triebel1983theory}\label{lemma:inclusoes} Let $0< \zeta_1\leq\zeta_2\leq \infty,0<t\leq \infty$ and $0\leq s_2\leq s_1<\infty$. If $s_1-1/\zeta_1=s_2-1/\zeta_2,$ then $B_{s_1,\zeta_1,t}\subset B_{s_2,\zeta_2,t}$. In particular, for $\zeta_2=\infty$ and $s_1>1+1/\zeta_1$ it follows that $B_{s_1,\zeta_1,t}\subset B_{s_2,\infty,t}\subseteq B_{s_2,\infty,\infty}\subset$ Lip.
\end{lemma}

\begin{lemma}\citep[Prop 4.3.1]{triebel2010theory3}\label{lemma:comp_besov}
    Let $s>1,1\leq \zeta,t\leq \infty$. If $f\in B_{s,\zeta,t}$ and $G\in\mathcal{C}^k([a,b])$ with $k>s$ satisfies $0<m\leq G'(x)\leq M<\infty$ for $x\in [a,b]$, then $f\circ G^{-1}\in B_{s,\zeta,t}.$ 
\end{lemma}

\begin{lemma}\citep[Sec. 6.10]{Meyer_1993}\label{lemma:wav_besov} For an orthonormal wavelet basis such that $\psi,\phi\in\mathcal{C}^{k'},k'>s>1$ and let $f$ be written as in \eqref{eq:mra}. We have that
\begin{align*}
    f\in B_{s,\zeta,t} \iff \begin{cases}
        \left(\sum_{j=j_0}^\infty\left[2^{j(s+1/2-1/\zeta)}\left(\sum_{k\in\mathbb{Z}}|d_{j,k}|^\zeta\right)^{1/\zeta}\right]^t\right)^{1/t}<\infty\\
        \left(\sum_{k\in\mathbb{Z}}|c_{j_0,k}|^\zeta\right)^{1/\zeta}<\infty
    \end{cases}
\end{align*}
replacing the norms by $\sup$ if the parameter is infinite. In particular,
$$L=\max\left\{\left(\sum_{k\in\mathbb{Z}}|c_{j_0,k}|^\zeta\right)^{1/\zeta}, \sup_{j\geq j_0}2^{j(s+1/2-1/\zeta)}\left(\sum_{k\in\mathbb{Z}}|d_{j,k}|^\zeta\right)^{1/\zeta}\right\}<\infty.$$
\end{lemma}
    
\begin{proposition}\label{prop:rate_wavelets}
Let $1\leq \zeta,t\leq\infty,s>1+1/\zeta$, $f:[0,1]\to \mathbb{R}, f\in B_{s,\zeta,t}$ and $X_1,\ldots, X_n$ be an i.i.d. sample with distribution function $G\in\mathcal{C}^k([a,b])$ with $k>s$ that satisfies $0<m\leq G'(x)\leq M<\infty$ for $x\in [a,b]$. Denote the warped wavelet expansion of $f$ by $f(x)=\sum_{j=-1}^\infty\sum_k\beta_{j,k}\psi_{j,k}(G(x))$, the ECDF estimator of $G$ by $\hat{G}_n$ and let $$\hat{f}^J(x) =\sum_{j=-1}^J\sum_k\beta_{j,k}\psi_{j,k}(\hat{G}_n(x)).$$ 
 If $\psi\in\mathcal{C}^{k'},k'>s$, then for $1\leq r< \infty$
$$\mathbb{E}\|f-\hat{f}^J\|_r^r \leq C_12^{-Jrs^{(r)}}+C_2n^{-r/2},$$
where $s^{(r)}=s-\max\{1/\zeta-1/r,0\}$, and $C_1$ and $C_2$ do not depend on $J.$
\end{proposition}
\begin{proof}
By Lemma \ref{lemma:comp_besov}, $f\circ G^{-1}\in B_{s,\zeta,t}$, so that by Lemma \ref{lemma:wav_besov} 
$$\sum_{k=0}^{2^j-1}|\beta_{j,k}|^\zeta\leq2^{-\zeta j(s+1/2-1/\zeta)}L^\zeta<\infty.$$
Since $\psi\in\mathcal{C}^1$, we also have that $\|\psi_{j,k}\|_\infty\leq c2^{j/2}$, $\|\psi'_{j,k}\|_\infty\leq c2^{3j/2}$. Also, each point $x\in[0,1]$ lies in the support of at most $c$ of $\psi_{j,k}$ for each $j$ fixed because the domain of $\psi$ is $[0,c]$ and $\psi(2^jx-k)\neq0$ requires $k\in (2^jx-c, 2^jx)$, an open interval with at most $c$ integers. In addition,
\begin{align*}
    \|\psi_{j,k}(G)\|_r^r&=\int_0^1\left|\psi_{j,k}(G(x))\right|^rdx=\int_0^1\frac{\left|\psi_{j,k}(y)\right|^r}{g(G^{-1}(y))}dy\leq \frac{1}{m}\int_0^1|2^{j/2}\psi(2^{j}y-k)|^rdy\\
    &=\frac{2^{jr/2}}{m}\int_0^1|\psi(2^jy-k)|^rdy=\frac{2^{j(r/2-1)}}{m}\int_{-k}^{2^j-k}|\psi(u)|^rdu\leq \frac{2^{j(r/2-1)}}{m}\|\psi\|_r^r\\
    &\leq c\frac{2^{j(r/2-1)}}{m}\|\psi\|_\infty^r\leq c^{r+1}\frac{2^{j(r/2-1)}}{m}.
\end{align*}

Therefore, for each $j\geq0$ (for $j=-1$, the result is the same as for $j=0$) fixed, using that $|\sum_{k=1}^cx_k|^r\leq c^{r-1}\sum_{k=1}^c|x_k|^r$ by convexity, we have that
\begin{align*}
    \left\|\sum_{k=0}^{2^j-1}\beta_{j,k}\psi_{j,k}(G)\right\|_r^r& \leq c^{r-1} \sum_{k=0}^{2^j-1}|\beta_{j,k}|^r\|\psi_{j,k}(G)\|_r^r\leq \frac{c^{2r}2^{j(r/2-1)}}{m}\sum_{k=0}^{2^j-1}|\beta_{j,k}|^r.
\end{align*}
If $\zeta\leq r,$ $(\sum_{k=0}^{2^j-1}|\beta_{j,k}|^r)^{1/r}\leq( \sum_{k=0}^{2^j-1}|\beta_{j,k}|^\zeta)^{1/\zeta}$, so 
$$2^{j(r/2-1)}\sum_{k=0}^{2^j-1}|\beta_{j,k}|^r\leq L^r2^{j(r/2-1)-jr(s+1/2-1/\zeta)}=L^r2^{-jr(s-1/\zeta+1/r)}=L^r2^{-jrs^{(r)}}.$$
Otherwise, $\zeta>r$ and by Hölder's inequality, $(\sum_{k=0}^{2^j-1}|\beta_{j,k}|^r)^{1/r}\leq 2^{j(1/r-1/\zeta)}(\sum_{k=0}^{2^j-1}|\beta_{j,k}|^\zeta)^{1/\zeta}$. Then,
$$2^{j(r/2-1)}\sum_{k=0}^{2^j-1}|\beta_{j,k}|^r\leq L^r2^{j(r/2-1)+jr(1/r-1/\zeta)-jr(s+1/2-1/\zeta)}=L^r2^{-jrs}=L^r2^{-jrs^{(r)}}.$$

In both cases,
$$\left\|\sum_{k=0}^{2^j-1}\beta_{j,k}\psi_{j,k}(G)\right\|_r\leq \frac{c^2L}{m^{1/r}}2^{-js^{(r)}}$$

In a similar way, 
$$\left\|\sum_{k=0}^{2^j-1}\beta_{j,k}\psi'_{j,k}(G)\right\|_\infty\leq  c\cdot c2^{3j/2}\max_{0\leq k\leq2^j-1}|\beta_{j,k}|\leq c^2L2^{3j/2-j(s+1/2-1/\zeta)}\leq c^2L2^{-j(s-1-1/\zeta)}$$

Let $f^J(x)=\sum_{j=-1}^J\sum_{k=0}^{2^j-1}\beta_{j,k}\psi_{j,k}(G(x))$ be the truncated estimator using the true basis. Then
\begin{align*}
    \|f-\hat{f}^J\|_r^r&\leq 
    2^{r-1}\left(\|f-{f}^J\|_r^r+\|f^J-\hat{f}^J\|_r^r\right).
\end{align*}
On the one hand, since $f(x)-f^J(x)=\sum_{j=J+1}^\infty\sum_{k=0}^{2^j-1}\beta_{j,k}\psi_{j,k}(G(x))$, it follows that
\begin{align*}
\|f-f^J\|_r&=\left\|\sum_{j=J+1}^\infty\sum_{k=0}^{2^j-1}\beta_{j,k}\psi_{j,k}(G)\right\|_r\leq \sum_{j=J+1}^\infty \frac{c^2L}{m^{1/r}}2^{-js^{(r)}}=\frac{c^2L}{m^{1/r}(2^{s^{(r)}}-1)}2^{-Js^{(r)}}\\
&=\tilde{C}_12^{-Js^{(r)}}.
\end{align*}
Therefore, $\|f-f^J\|_r^r\leq C^r2^{-Jrs^{(r)}}.$ On the other hand, since $\psi\in \mathcal{C}^{k'},k'>1$, by the Mean Value Theorem
\begin{align*}
   \|f^J-\hat{f}^J\|_\infty&=\sup_{x\in[0,1]}\left|f^J(x)-\hat{f}^J(x)\right|= \sup_{x\in[0,1]}\left|\sum_{j=-1}^J\sum_{k=0}^{2^j-1}\beta_{j,k}[\psi_{j,k}(G(x))-\psi_{j,k}(\hat{G}_n(x))]\right|\\
   &\leq \sum_{j=-1}^J \sup_{x\in[0,1]}\left|\sum_{k=0}^{2^j-1}\beta_{j,k}\psi'_{j,k}(x)\right|\sup_{x\in[0,1]}\left|G(x)-\hat{G}_n(x)\right|\\
   &\leq \|G-\hat{G}_n\|_\infty\left[2c^2L+\sum_{j=1}^Jc^2L2^{-j(s-1-1/\zeta)}\right]\\
   &=\|G-\hat{G}_n\|_\infty c^2L\left[2+\frac{1-2^{-J(s-1-1/\zeta)}}{2^{s-1-1/\zeta}-1}\right]\\
   &\leq \|G-\hat{G}_n\|_\infty c^2L\left[2+\frac{1}{2^{s-1-1/\zeta}-1}\right]=C_2'\|G-\hat{G}_n\|_\infty.
\end{align*}
By the Dvoretzky–Kiefer-Wolfowitz inequality, $P(\sup_x|G(x) - \hat{G}_n(x)|>\epsilon)\leq 2e^{-2n\epsilon^2}$, so
$$\mathbb{E}\|G-\hat{G}_n\|_\infty^r=\int_0^\infty r\lambda^{r-1}P(\|G - \hat{G}_n\|_\infty>\lambda)d\lambda\leq \int_0^\infty 2r\lambda^{r-1}e^{-2n\lambda^2}d\lambda\leq r\Gamma(r/2)(2n)^{-r/2}$$
and it follows that $$\mathbb{E}\|f^J-\hat{f}^J\|_r^r\leq \mathbb{E}\|f^J-\hat{f}^J\|_\infty^r\leq C_2'^r r\Gamma(r/2)2^{-r/2}n^{-r/2}=\tilde{C}_2n^{-r/2}.$$

Therefore,
\begin{align*}
    \mathbb{E}\|f-\hat{f}^J\|_r^r&\leq 
    2^{r-1}\left(\|f-{f}^J\|_r^r+\|f^J-\hat{f}^J\|_r^r\right)\leq 2^{r-1}\tilde{C}_1^r2^{-Jrs^{(r)}}+2^{r-1}\tilde{C}_2n^{-r/2}\\&=C_12^{-Jrs^{(r)}}+C_2n^{-r/2}.
\end{align*}
\end{proof}

We now prove Proposition \ref{prop:rate_wwavkan_deep_hat} for the case of 3 layers and then discuss how to prove the original statement.

\begin{lemma} \label{lemma:rate_wwavkan_besov1}
Assume that (A3) and (A4) hold with $L=3$, and that we have a random sample $\pmb{X}_1,\pmb{X}_2,\ldots, \pmb{X}_n$, where $\pmb{X}_1\in[0,1]^p$. Then, the oracle estimator $\hat{f}^J$ satisfies
\begin{equation}\label{eq:prop51}
    \mathbb{E}\norm{f - \hat{f}^J}_r^r  \leq C\left(2^{-Jrs^{(r)}}+n^{-r/2}\right)
\end{equation}
for some $C>0.$
\end{lemma}
\begin{proof}
By the convexity of the function $h(x) =|x|^r$, it follows that $|x-y|^r\leq 2^{r-1}(|x|^r+|y|^r)$ and $|\sum_{q=1}^Qx_q|^r\leq Q^{r-1}\sum_{q=1}^Q|x_q^r|$. We start from the left hand side of \eqref{eq:prop51} and use these properties
\begin{align*}
    \mathbb{E}&\left\| \sum_{q=1}^{Q}f_q\left(\sum_{l=1}^p f_{q,i}\right)- \sum_{q=1}^{Q}\hat{f}^J_q\left(\sum_{l=1}^p\hat{f}^J_{q,i}\right) \right\|_r^r\leq \\
    &\leq 2^{r-1}\Bigg[  \mathbb{E}\left\| \sum_{q=1}^{Q}f_q\left(\sum_{l=1}^p f_{q,i}\right)-\sum_{q=1}^{Q} f_q\left(\sum_{l=1}^p\hat{f}^J_{q,i}\right) \right\|_r^r \\&\qquad+\mathbb{E}\left\| \sum_{q=1}^{Q}f_q\left(\sum_{l=1}^p\hat{f}^J_{q,i}\right)- \sum_{q=1}^{Q}\hat{f}^J_q\left(\sum_{l=1}^p\hat{f}^J_{q,i}\right) \right\|_r^r\Bigg]\\
    &\leq (2Q)^{r-1}\Bigg[ \sum_{q=1}^{Q} \mathbb{E}\left\| f_q\left(\sum_{l=1}^p f_{q,i}\right)- {f}_q\left(\sum_{l=1}^p\hat{f}^J_{q,i}\right) \right\|_r^r \\
    &\qquad\qquad+\sum_{q=1}^{Q}\mathbb{E}\left\| {f}_q\left(\sum_{l=1}^p\hat{f}^J_{q,i}\right)- \hat{f}^J_q\left(\sum_{l=1}^p\hat{f}^J_{q,i}\right) \right\|_r^r\Bigg]
\end{align*}

  To bound the $q$-th term of the first sum, we use the assumption that $f_q\in B_{s_q,\zeta_q,t_q}$, with $1\leq \zeta_q,t_q\leq \infty$ and $s_q>1+1/\zeta_q$, so that $f_q\in$ Lip by Lemma \ref{lemma:inclusoes} and we can bound it by $\|f_q\|_{\text{Lip}}^r \, \mathbb{E}\left\| \sum_{l=1}^pf_{q,i} - \sum_{l=1}^p\hat{f}^J_{q,i}\right\|_r^{r}$. By assumption, $\sum_{l=1}^p f_{q,i}(X_l)$ has c.d.f. $G_q$ and density $g_q$, $0<m\leq g_q\leq M<\infty$ and we can apply Proposition \ref{prop:rate_wavelets} to bound each term in the first sum by $C_12^{-Jrs^{(r)}}+C_2n^{-r/2}$.

Using these bounds,
\begin{align*}
    &\mathbb{E}\left\| \sum_{q=1}^{Q}f_q\left(\sum_{l=1}^p f_{q,l}\right)- \sum_{q=1}^{Q}\hat{f}^J_q\left(\sum_{l=1}^p\hat{f}^J_{q,l}\right) \right\|_r^r\\
    &\qquad\leq (2Q)^{r-1}\left[  QC_12^{-Jrs^{(r)}}+QC_2n^{-r/2}+C_3^r\sum_{q=1}^{Q}\mathbb{E}\left\| \sum_{l=1}^pf_{q,l} - \sum_{l=1}^p\hat{f}^J_{q,l}\right\|_r^{r}\right]\\
    &\qquad\leq (2Q)^{r-1}\left[  QC_12^{-Jrs^{(r)}}+QC_2n^{-r/2}+C_3^rp^{r-1}\sum_{q=1}^{Q}\sum_{l=1}^p\mathbb{E}\left\| f_{q,l} - \hat{f}^J_{q,l}\right\|_r^{r}\right].
\end{align*}

Since $0<m\leq g_{\pmb{X}}^{(i)}\leq M <\infty$, we can bound $\mathbb{E}\left\| f_{q,l} - \hat{f}^J_{q,l}\right\|_r^r$ by $C_12^{-Jrs^{(r)}}+C_2n^{-r/2}$ using Proposition \ref{prop:rate_wavelets}. Applying this bound, we conclude that 
$$\mathbb{E}\norm{f - \hat{f}^J}_r^r  \leq (2Q)^{r-1}\left[  QC_12^{-Jrs^{(r)}}+QC_2n^{-r/2}+C_3^rp^rQ(C_12^{-Jrs^{(r)}}+C_2n^{-r/2})\right]$$
as required.

\end{proof}

We now discuss the proof of Proposition \ref{prop:rate_wwavkan_deep_hat}.
\begin{proof}
The proof is similar to the proof of Lemma \ref{lemma:rate_wwavkan_besov1} and is based on using the same argument sequentially to apply the bound from Proposition \ref{prop:rate_wavelets}. The hypothesis on the densities being bounded above and below is just to ensure that it can be applied. 
\end{proof}

\subsection{Proof of Corollary \ref{cor:rate_warped_wavelets}}
\begin{proof}
We only give the idea of the proof here. The bound on the covering number of the class of estimators for a fixed $j$ with $\delta=1/n$ is $C2^j\log(n)$ for some $C>0$, so the $\log(n)$ term still appears. By similar arguments as the ones used to prove the result for WWKAN the result for $\hat{f}^{\hat{J}}$ follows.
\end{proof}

\vskip 0.2in
\bibliography{references}

\end{document}